\documentclass{article}
\usepackage{arxiv2col}
\usepackage{times}
\usepackage[utf8]{inputenc}
\usepackage{microtype}
\usepackage[small]{caption}
\usepackage{amsmath,amssymb,amsthm}
\usepackage{booktabs}
\usepackage{tabularx}
\usepackage{graphicx}
\usepackage{enumitem}
\usepackage{pifont}
\usepackage{url}
\usepackage[table]{xcolor}
\usepackage{tikz}
\usetikzlibrary{arrows.meta}
\usepackage{placeins}
\usepackage[hidelinks]{hyperref}

\definecolor{charcoal}{HTML}{232733}
\definecolor{cnavy}{HTML}{35547A}
\definecolor{cprimary}{HTML}{56739C}
\definecolor{cteal}{HTML}{247A6D}
\definecolor{csoftteal}{HTML}{3B6E75}
\definecolor{csofttealbg}{HTML}{EFF6F6}
\definecolor{crose}{HTML}{B55660}
\definecolor{cmuted}{HTML}{98A0B0}
\definecolor{oursbg}{HTML}{ECF1F8}
\definecolor{ourslight}{HTML}{F5F7FB}
\definecolor{bluecol}{HTML}{F1F5FB}
\definecolor{bluerow}{HTML}{F3F6FB}
\definecolor{pillbg}{HTML}{F0F3F8}

\newcolumntype{Y}{>{\centering\arraybackslash}X}
\newcolumntype{L}{>{\raggedright\arraybackslash}X}
\newcolumntype{R}{>{\raggedleft\arraybackslash}X}
\newcolumntype{A}[1]{>{\hsize=#1\hsize\raggedright\arraybackslash}X}
\newcolumntype{C}[1]{>{\hsize=#1\hsize\centering\arraybackslash}X}
\newcolumntype{M}[1]{>{\hsize=#1\hsize\centering\arraybackslash}X}
\newcolumntype{D}[1]{>{\hsize=#1\hsize\raggedleft\arraybackslash}X}

\newcommand{\supptabsetup}{%
  \setlength{\aboverulesep}{0pt}%
  \setlength{\belowrulesep}{0pt}%
  \renewcommand{\arraystretch}{1.03}%
}
\newcommand{\cmark}{\leavevmode{\color{cteal}\textbf{\ding{51}}}}
\newcommand{\xmark}{\leavevmode{\color{crose}\ding{55}}}
\newcommand{\icoDot}{\tikz[baseline=-0.42ex]\fill[cprimary!85] (0,0) circle (1.45pt);}
\newcommand{\icoSq}{\tikz[baseline=-0.36ex]\fill[cnavy!85] (-1.4pt,-1.4pt) rectangle (1.4pt,1.4pt);}
\newcommand{\icoBull}{\tikz[baseline=-0.38ex]\fill[cprimary] (0,0) circle (1.35pt);}
\newcommand{\zval}{\textcolor{cmuted}{0.00}}
\newcommand{\zpct}{\textcolor{cmuted}{0.0\%}}
\newcommand{\dval}{\textcolor{cmuted}{--}}
\newcommand{\nval}{\textcolor{cmuted}{None}}
\newcommand{\failTag}{\textcolor{crose}{\textbf{Fail}}}
\newcommand{\sarr}{\,\tikz[baseline=-0.48ex]\draw[-{Stealth[length=3.0pt,width=2.5pt,inset=0.5pt]}, line width=0.58pt, draw=cprimary] (0,0)--(5.6pt,0);\,}
\newcommand{\seedPill}[2]{\tikz[baseline=-0.54ex]\node[fill=pillbg, draw=cprimary!25, line width=0.3pt, rounded corners=2.0pt, inner xsep=3.2pt, inner ysep=0.55pt, font=\footnotesize\bfseries, text=charcoal]{#1\,\tikz[baseline=-0.46ex]\draw[-{Stealth[length=2.8pt,width=2.4pt,inset=0.5pt]}, line width=0.58pt, draw=cprimary] (0,0)--(5.0pt,0);\,#2};}

\newtheorem{proposition}{Proposition}
\newtheorem{corollary}{Corollary}
\newtheorem{remark}{Remark}

\title{Accounting for Seed Noise in Language Model Pretraining:\\From Checkpoint Spread to Proxy Recipe Rankings}
\author{
Jinyu Tian\\
\affiliations
Beihang University
}

\date{}

\hypersetup{
  pdftitle={Accounting for Seed Noise in Language Model Pretraining: From Checkpoint Spread to Proxy Recipe Rankings},
  pdfauthor={Jinyu Tian},
  pdfcreator={},
  pdfproducer={}
}

\begin{document}
\maketitle
\thispagestyle{plain}

\begin{abstract}
Small-scale language model pretraining routinely guides billion-parameter recipe and architecture choices, yet cost-saving shortcuts often obscure random seed noise. Separating genuine gains from seed noise hinges on three sequential questions: whether cross-seed variance can be estimated from one run, which random sources multi-seed runs must vary, and when few-seed proxy rankings support scaling up. Combining formal bounds with four public multi-seed suites and a controlled crossed grid, we link these stages into one evaluation framework. \ding{182}~Within-run checkpoint spread cannot certify high cross-task correlation at few-seed budgets, and its error-bar bias flips sign between discrete accuracy and log-perplexity even after linear detrending, requiring direct multi-seed runs. \ding{183}~Two-way variance decomposition and our crossed grid show that single-source runs leave all-source floors unidentified at any seed count while cross-recipe heteroscedasticity rules out variance pooling, requiring bundled or crossed seeds with recipe-specific variances. \ding{184}~Using those variances, dependence-aware Welch testing separates pairwise transfer, certified winners, and top-1 picks, while target-free $\mathrm{SNR}_{\mathrm{sep}}$ tracks observed pairwise transfer at Spearman $+0.839$ on single-run 8.7B Datablations targets and $+0.813$ on DataDecide. Together, these bounds, designs, and diagnostics turn heuristic proxy shortcuts into principled pretraining experiments.
\end{abstract}

\section{Introduction}
\label{sec:intro}

Small-scale language model pretraining runs increasingly drive billion-parameter decisions on data curation and model architecture~\cite{xie2023doremi,liu2024regmix,bhagia2025ladders,datadecide2025,tencent2026}. In practice, candidate recipes often differ by narrow margins on downstream benchmarks while budgets permit only one or a few random seeds per configuration. Judging whether such a margin reflects a genuine improvement requires knowing the cross-seed outcome standard deviation $\sigma$, which compounds weight initialization, data ordering, their interaction, and hardware nondeterminism~\cite{dodge2020finetuning,bouthillier2021variance,nondeterminism2021}. Because running full multi-seed grids across all random sources is prohibitively expensive at pretraining scale, practitioners routinely turn to cost-saving shortcuts: estimating $\sigma$ from a single run's final checkpoints, setting an all-source significance floor from single-source runs, or selecting target-scale recipes directly from few-seed proxy rankings. Before committing large-scale compute, an experimenter faces a fundamental question: what does each low-cost design actually measure, where do its statistical limits lie, and which pretraining claims can the resulting evidence support?

\begin{figure*}[!t]
\centering
\includegraphics[width=\textwidth]{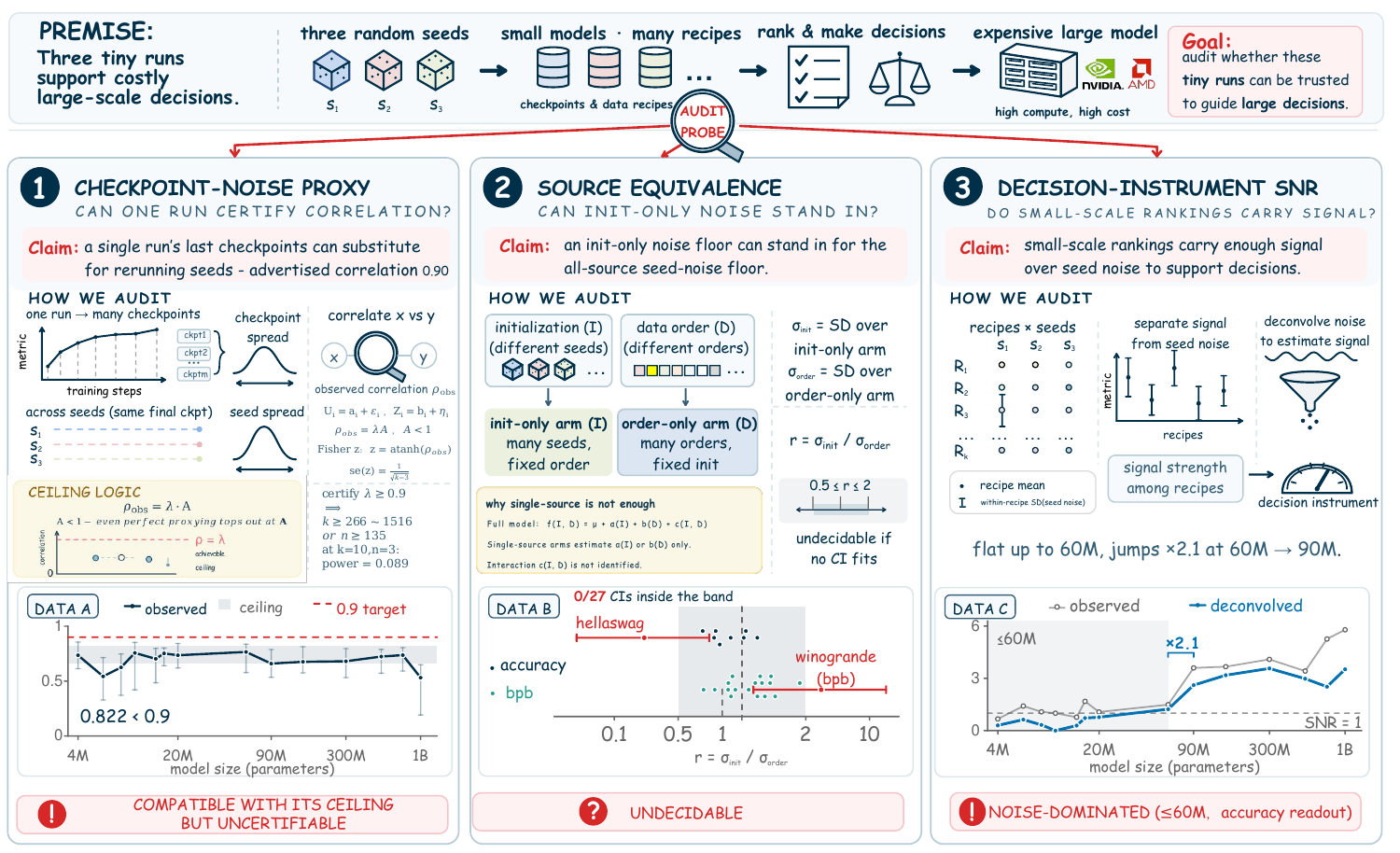}
\caption[Overview of the three experimental-design stages]{Analytical bounds, source non-identifiability, and target-free separability link pretraining variance estimation to proxy recipe rankings. \textbf{Left, Section~\ref{sec:proxy}:} attenuation and Fisher-$z$ power bounds cap few-seed correlation certification of within-run checkpoint spread, while downstream error-bar bias reverses sign across metric families beyond the correlational baseline of \citeauthor{signalandnoise2025}~\shortcite{signalandnoise2025}. \textbf{Middle, Section~\ref{sec:sources}:} two-way variance decomposition leaves source interactions unidentified from single-source arms at any seed count, and $0/27$ analytic $F$ intervals on 1B single-source runs fall inside $[0.5, 2]$ alongside $2/27$ under bootstrap, motivating crossed and bundled designs. \textbf{Right, Section~\ref{sec:ranking}:} target-free deconvolved separability $\mathrm{SNR}_{\mathrm{sep}}$ separates noise-dominated small-scale readouts from resolved regimes on DataDecide accuracy, with cross-stack Datablations validation and OSCAR scale shift in Figure~\ref{fig:crossstack}.}
\label{fig:main3}
\end{figure*}

Consider a concrete recipe screen at 150M parameters, where two candidate mixtures differ by under one accuracy point across three random seeds. Reading an error bar from a single run's final checkpoints flips from underestimating cross-seed noise on discrete accuracy to overestimating it severalfold once evaluated on validation perplexity; holding data order fixed to save runs conceals variance from source interactions and hardware nondeterminism; and even a proxy panel whose recipe gaps rise well above seed noise, as in OSCAR repetition experiments, can drop to near-chance agreement with an 8.7B target. Without accounting for each source of uncertainty, an apparent small-scale win can reflect measurement bias or scale shift instead of a real improvement.

Analytically, these failure modes stem from classical statistical limits compounded by modern pretraining dynamics. Errors-in-variables attenuation, two-way variance decomposition, and dependent multiple-testing theory govern how finite sampling and fixed factors distort observed margins, while neural pretraining adds late-stage metric drift and GPU-level nondeterminism. Addressing both sources of distortion requires bounding few-seed correlation power while calibrating magnitude on the target metric, varying random sources jointly with identical-seed reruns to isolate interactions, hardware noise, and recipe-specific variance, and deconvolving finite-seed noise from recipe dispersion before pairwise hypothesis testing across candidates.

Recent studies have advanced small-scale proxy curation and pretraining stability analysis, introducing trajectory-level noise estimators, single-source baselines, and multi-seed proxy ladders. Yet prior work typically validates each shortcut at a single workflow stage, such as cross-task proxy correlation or decoupled arms, without tracing how variance errors propagate downstream. Figure~\ref{fig:main3} maps how each stage governs the statistical inputs required by the next across pretraining: uncalibrated single-run proxies force direct multi-seed runs; unidentified single-source interactions and recipe-dependent variance then require bundled or crossed seeds with recipe-specific noise estimates; and those estimates determine which proxy rankings survive seed noise.

\begin{table*}[!t]
\centering
\small
\begingroup
\setlength{\aboverulesep}{0pt}
\setlength{\belowrulesep}{0pt}
\renewcommand{\arraystretch}{1.01}
\newcommand{\tstrut}{\rule{0pt}{2.02ex}}
\newcommand{\bstrut}{\rule[-0.52ex]{0pt}{0pt}}
\begin{tabularx}{\textwidth}{>{\kern4pt}l l l Y Y Y Y<{\kern4pt}}
\toprule
\multicolumn{3}{c}{\tstrut\bstrut\textbf{Empirical Testbed}} & \multicolumn{4}{c}{\textbf{Variance-Design Coverage}} \\
\cmidrule(r){1-3} \cmidrule(l){4-7}
\tstrut\bstrut\textbf{Testbed} & \textbf{Stack} & \textbf{Scale} & \textbf{Trajectories} & \textbf{Single-Source} & \textbf{Crossed Reruns} & \textbf{Recipe Ladder} \\
\midrule
\tstrut\textbf{DataDecide} & OLMo & 4M--1B & \cmark & \xmark & \xmark & \cmark \\
\textbf{Signal \& Noise} & OLMo-2 & 1B & \cmark & \cmark & \xmark & \xmark \\
\textbf{PolyPythias} & Pythia & 14M--410M & \cmark & \cmark & \xmark & \xmark \\
\textbf{Datablations} & GPT-2 & 2.8B--8.7B & \xmark & \xmark & \xmark & \cmark \\
\rowcolor{ourslight}\bstrut\textbf{Crossed Grid $\cdot$ Ours} & OLMo & 20M & \xmark & \cmark & \cmark & \xmark \\
\midrule
\rowcolor{oursbg}\tstrut\bstrut\textbf{Combined $\cdot$ Ours} & \textbf{Multi-stack} & \textbf{4M--8.7B} & \cmark & \cmark & \cmark & \cmark \\
\bottomrule
\end{tabularx}
\endgroup
\caption[Coverage of pretraining variance-design dimensions across testbeds]{No single release spans all four variance-design dimensions; combining four suites with our 20M crossed grid closes every gap.}
\label{tab:testbeds}
\end{table*}

To test each link in this chain, we combine analytical bounds and variance decomposition~\cite{searle1992variance} with four public multi-seed pretraining suites~\cite{muennighoff2023scaling,datadecide2025,signalandnoise2025,polypythias2025} and our controlled 54-run 20M crossed rerun grid, yielding three main findings:
\begin{enumerate}[label=\textbf{\arabic*)}, leftmargin=*, labelsep=0.4em, itemsep=2pt, topsep=3pt, parsep=0pt]
\item \textbf{Checkpoint Spread Flips Bias Across Metrics:} Three-seed tests lack power to certify high cross-task correlation, while the proxy underestimates discrete accuracy noise by $1.5\times$ to $1.8\times$ yet overestimates log-perplexity noise by $1.1\times$ to $7\times$, where linear detrending alone fails to restore magnitude calibration across scales.
\item \textbf{Single-Source Runs Leave Variance Floors Unidentified:} Two-way variance decomposition proves non-identifiability at any seed count, our 20M crossed grid isolates dominant hardware rerun noise from source interactions, and cross-recipe heteroscedasticity rules out global variance pooling across mixtures.
\item \textbf{Local Separability Filters Noise Without Guaranteeing Alignment:} Pairing $\mathrm{SNR}_{\mathrm{sep}}$ with recipe-specific, dependence-aware Welch testing separates pairwise accuracy, certified winners, and top-1 picks; $\mathrm{SNR}_{\mathrm{sep}}$ tracks observed transfer across DataDecide at $+0.813$ and single-run 8.7B Datablations targets at $+0.839$, while high-SNR OSCAR failures show that clearing local seed noise is necessary yet insufficient to guarantee target alignment.
\end{enumerate}
Sections~\ref{sec:proxy} to~\ref{sec:ranking} develop these bounds, experimental designs, and target-free diagnostics step by step, showing how explicit variance modeling separates local seed noise from cross-scale shift and clarifies what small-scale pretraining runs can reliably tell us about target-scale training.

\section{Problem Setup}
\label{sec:setup}

Comparing recipes $r$ on a downstream task at fixed scale rests on an outcome $Y_r(i, d, \varepsilon)$ shaped by weight initialization $i$, data ordering $d$, and hardware noise $\varepsilon$, with all-source standard deviation $\sigma_r$. Low-cost workflows substitute late-checkpoint spread for $\sigma_r$ (Section~\ref{sec:proxy}), single-source or shared-baseline variance for $\sigma_r^2$~\cite{tencent2026} (Section~\ref{sec:sources}), and few-seed proxy orderings for target rankings (Section~\ref{sec:ranking}).

Testing all three substitutions requires combining the five testbeds in Table~\ref{tab:testbeds}. Bundled ladders in DataDecide~\cite{datadecide2025}, trained near five-times Chinchilla~\cite{hoffmann2022chinchilla} and scored on OLMES~\cite{gu2025olmes} and Paloma~\cite{magnusson2024paloma}, together with Pythia-based PolyPythias~\cite{biderman2023pythia,polypythias2025}, cover cross-metric calibration, recipe heteroscedasticity, and scale-ladder rankings. Single-source arms on OLMo~2 in Signal and Noise~\cite{olmo2025,signalandnoise2025} and on PolyPythias vary $i$ or $d$ separately while leaving interactions confounded with $\varepsilon$. We close remaining gaps with a 54-run 20M crossed rerun grid and a second recipe ladder from Datablations~\cite{muennighoff2023scaling}.

\section{Checkpoint Spread Proxies}
\label{sec:proxy}

Estimating cross-seed noise $\sigma_r$ from a single run is attractive because late checkpoints are already saved at zero extra compute. For a given task, let $x$ be the relative standard deviation across a run's final $m$ checkpoints and $y$ the true relative standard deviation across $n$ seeds, so $y/x > 1$ indicates underestimation and $y/x < 1$ overestimation. Two questions govern this estimator: whether few-seed budgets can certify high cross-task correlation between $x$ and $y$, and whether $x$ transfers across metrics as a numerical error bar.

\subsection{Few-Seed Certification Ceiling}
\label{sec:proxy-ceiling}
Even an ideal proxy is observed across $m$ checkpoints and compared against $n$ seeds over $k$ independent tasks. Under independent normal checkpoint and seed arms on task $t$, relative-spread estimators $S_{x,t}$ and $S_{y,t}$ decompose in log space as $\log S_{x,t} = a_t + \eta_{x,t}$ and $\log S_{y,t} = b_t + \eta_{y,t}$, where latent log-noise levels $a_t, b_t$ share cross-task variance $\sigma_a^2$ and correlation $\lambda$. Because scaled normal sample variances follow $\chi^2$ laws with $\nu_x = m - 1$ and $\nu_y = n - 1$ degrees of freedom, $\eta_{x,t} = \tfrac{1}{2}\log(\chi^2_{\nu_x}/\nu_x)$ and $\eta_{y,t} = \tfrac{1}{2}\log(\chi^2_{\nu_y}/\nu_y)$ enter as independent additive errors with trigamma variances $\psi_1(\nu_x/2)/4$ and $\psi_1(\nu_y/2)/4$, inflating both marginal variances above $\sigma_a^2$ and attenuating observed correlation below $\lambda$~\cite{spearman1904}. For sample correlation $\hat{\rho}$ across $k$ tasks, Fisher's transform $\operatorname{atanh}(\hat{\rho}) \xrightarrow{d} {\mathcal{N}\bigl(\operatorname{atanh}(\rho), (k - 3)^{-1}\bigr)}$ makes testing the composite null $\lambda \le R_0$ against the oracle alternative $\lambda = 1$ with known attenuation $A$ least favorable at $\lambda = R_0$, capping level-$\alpha$ power at $\Phi\bigl({\sqrt{k - 3}}\,[\operatorname{atanh}(A) - \operatorname{atanh}(A R_0)] - z_{1-\alpha}\bigr)$. Treating $A$ as known only favors the test, and inverting this ceiling gives Proposition~\ref{prop:t1-bound}.

\begin{proposition}
\label{prop:t1-bound}
Under this two-arm normal variance model, the population correlation of observed log-standard deviations is $\rho = \lambda A$ with attenuation factor
\begin{equation}
A = \Bigl[\Bigl(1 + \frac{\psi_1(\nu_x/2)}{4\sigma_a^2}\Bigr)\Bigl(1 + \frac{\psi_1(\nu_y/2)}{4\sigma_a^2}\Bigr)\Bigr]^{-1/2} < 1,
\label{eq:attenuation}
\end{equation}
and in the Fisher-$z$ limit experiment, any level-$\alpha$ test certifying $\lambda \ge R_0$ with power $1 - \beta$ requires
\begin{equation}
k \ge 3 + \frac{(z_{1-\alpha} + z_{1-\beta})^2}{\bigl[\operatorname{atanh}(A) - \operatorname{atanh}(A R_0)\bigr]^2}.
\label{eq:k-bound}
\end{equation}
\end{proposition}

\begin{corollary}
\label{cor:t1-n3}
At the DataDecide operating point with $k = 10$ tasks, $m \le 5$ checkpoints, $n = 3$ seeds, and $\hat{\sigma}_a = 0.74$, a level-$0.05$ Fisher-$z$ test of $\lambda \ge 0.9$ attains asymptotic power $0.088$ even for an ideal proxy with $\lambda = 1$; reaching $80\%$ power requires $k = 266$ to $1{,}516$ tasks depending on model scale, or $n \ge 159$ seeds at $m = 30$ checkpoints.
\end{corollary}

\begin{figure*}[!t]
\centering
\includegraphics[width=\textwidth]{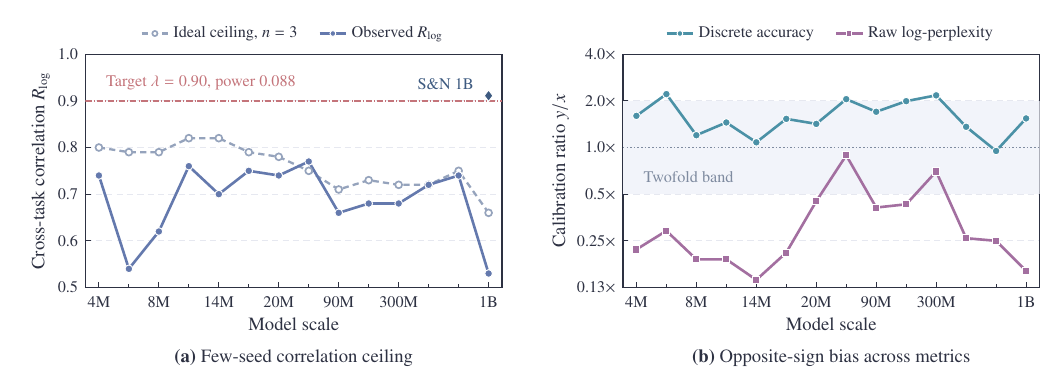}
\caption[Checkpoint-spread correlation ceiling and cross-metric calibration bias]{Observed cross-task correlations sit directly along a perfect proxy's three-seed attenuation ceiling in Panel~a, while numerical error-bar bias reverses direction between discrete accuracy underestimation and drifting log-perplexity overestimation in Panel~b.}
\label{fig:proxy}
\end{figure*}

\subsection{Opposite-Sign Metric Bias}
\label{sec:proxy-bias}
\citeauthor{signalandnoise2025}~\shortcite{signalandnoise2025} introduced checkpoint spread for cross-task correlation, and replicating their log-space protocol on 1B Signal and Noise reproduces that baseline at $R^2 = 0.82$ for initialization noise and $0.84$ for data-order noise against published $0.82$ and $0.86$, with median calibration ratio $y/x = 0.98$. On DataDecide~\cite{datadecide2025}, per-scale median correlations of $0.53$ to $0.77$ likewise track an ideal proxy's three-seed ceiling of $0.66$ to $0.82$ in Figure~\ref{fig:proxy}a, consistent with real ranking signal that three seeds cannot certify. Used as a numerical error bar in Figure~\ref{fig:proxy}b, however, the proxy reverses bias across metric families. Across $3{,}497$ discrete accuracy cells on DataDecide, checkpoint spread underestimates seed noise by a median of $1.47\times$, or $1.61\times$ after small-sample log correction, placing $53.9\%$ of cells inside $[0.5, 2]$ against $67.9\%$ for an ideal proxy under equal sampling noise. Ten-seed PolyPythias runs~\cite{polypythias2025} confirm a $1.8\times$ median underestimate. Bundling initialization and data order does not explain this gap either: on our 20M control where initialization-only and bundled spreads sit near $1.0\times$, checkpoint spread still underestimates seed noise by $2.4\times$ to $4.0\times$. On $3{,}839$ continuous Paloma log-perplexity cells, by contrast, late-stage loss drift across coarse checkpoint grids inflates raw spread and overestimates seed noise by $1.1\times$ to $7\times$, with scale medians $y/x$ from $0.14$ to $0.89$ that linear detrending alone fails to correct. No single conversion factor therefore transfers across metrics or scales, restricting checkpoint spread to calibrated relative screening and requiring multi-seed runs for error bars. Section~\ref{sec:sources} asks which random sources multi-seed runs must vary.

\section{Variance Source Identification}
\label{sec:sources}

When within-run proxies cannot calibrate error bars, experimenters must estimate $\sigma_r$ from multi-seed runs. A common shortcut varies one random source at a time~\cite{signalandnoise2025} or applies a single baseline's noise floor across candidates~\cite{tencent2026}. Two questions govern this practice: whether single-source arms can identify all-source variance $\sigma_r^2$, and whether one recipe's floor generalizes to others.

\subsection{Single-Source Non-Identifiability}
\label{sec:sources-nonid}
In reference-cell variance decomposition~\cite{searle1992variance}, each pretraining run's outcome takes the form $Y_r(i, d, \varepsilon) = \mu_r + a_r(i) + b_r(d) + c_r(i, d) + \varepsilon$, where the interaction $c_r$ vanishes along reference initialization $i_0$ and data order $d_0$. An initialization-only arm at $d_0$ identifies the marginal variance $\sigma_i^2$ of $a_r(I)$, and an order-only arm at $i_0$ identifies the marginal variance $\sigma_o^2$ of $b_r(D)$, yet under independent atomless sources $I \perp D$ those two coordinate slices have product measure zero and leave $c_r(i, d)$ unconstrained off the axes.

Even with $\varepsilon \equiv 0$, setting $c_r \equiv 0$ gives independent additivity $\sigma_{\mathrm{all}}^2 = \sigma_i^2 + \sigma_o^2$, while setting $c_r(i, d) = -b_r(d)$ off the reference slice cancels order variation elsewhere to leave $\sigma_{\mathrm{all}}^2 = \sigma_i^2$. Likewise, on a uniform $2 \times 2$ grid $\{0, 1\}^2$ with noiseless arm scores $T(0, 0) = 0$ and $T(1, 0) = T(0, 1) = 1$ so $\sigma_i^2 = \sigma_o^2 = 1/4$, varying the single unseen corner $T(1, 1) \in \{0, 2, 4\}$ shifts $\sigma_{\mathrm{all}}^2 / \sigma_i^2$ across $1, 2,$ and $9$ under identical single-source marginals. Conversely, when $c_r$ has non-negative covariance with both main effects, $\operatorname{Var}(c_r) \ge 0$ forces $\sigma_{\mathrm{all}}^2 \ge \sigma_i^2 + \sigma_o^2$, yielding our general single-source identifiability limit across sample sizes.

\begin{remark}
\label{rem:t2-nonid}
Under independent single-source arms with variances $\sigma_i^2, \sigma_o^2 > 0$, outcome processes sharing identical single-source marginals realize both $\sigma_{\mathrm{all}}^2 = \sigma_i^2$ and $\sigma_{\mathrm{all}}^2 = \sigma_i^2 + \sigma_o^2$ at any sample size; absent negative covariance between $c_r$ and main effects, $\sigma_{\mathrm{all}} / \sigma_i \ge \sqrt{1 + \sigma_o^2 / \sigma_i^2}$, a condition untestable from single-source arms.
\end{remark}

Existing multi-seed releases illustrate this gap. Across $27$ readouts on 1B Signal and Noise~\cite{signalandnoise2025}, initialization and order spreads sit near parity at median ratios $0.79$ and $1.17$, yet $0/27$ analytic $F$ intervals fall inside $[0.5, 2]$. On 160M PolyPythias~\cite{polypythias2025}, three-run decoupled arms leave interaction intervals spanning zero across all six tasks as marginal ratios drift from $0.49$ to $2.67$, and single runs per cell still confound $c_r(i, d)$ with hardware noise $\varepsilon$. To separate these components, we replicate identical seed pairs in a 54-run 20M control in Table~\ref{tab:crossed20m}.

\subsection{Crossed Control and Bundled Parity}
\label{sec:sources-crossed}
\begin{table*}[!t]
\centering
\small
\begingroup
\setlength{\tabcolsep}{3.0pt}
\setlength{\aboverulesep}{0pt}
\setlength{\belowrulesep}{0pt}
\renewcommand{\arraystretch}{1.02}
\newcommand{\tstrut}{\rule{0pt}{2.04ex}}
\newcommand{\bstrut}{\rule[-0.54ex]{0pt}{0pt}}
\begin{tabularx}{\textwidth}{>{\kern4pt}l M{0.86} M{0.94} >{\columncolor{bluecol}}M{1.18} M{0.92} M{0.84} M{0.90} M{1.14} >{\columncolor{csofttealbg}}M{1.22}<{\kern4pt}}
\toprule
& \multicolumn{4}{c}{\tstrut\bstrut\textbf{Source Standard Deviations (pp)}} & \multicolumn{2}{c}{\textbf{Interaction Share}} & \multicolumn{2}{c}{\textbf{All-Source Total (pp)}} \\
\cmidrule(lr){2-5} \cmidrule(lr){6-7} \cmidrule(l){8-9}
\tstrut\bstrut\textbf{Task} & \textbf{Init $\hat{\sigma}_i$} & \textbf{Order $\hat{\sigma}_o$} & \textbf{\textcolor{cnavy}{Hardw.\ $\hat{\sigma}_\varepsilon$}} & \textbf{Inter.\ $\hat{\sigma}_c$} & \textbf{Est.\ $\hat{\rho}$} & \textbf{95\% UB} & \textbf{Crossed $\hat{\sigma}_{\mathrm{all}}$} & \textbf{\textcolor{csoftteal}{Bundled $\hat{\sigma}_{\mathrm{bun}}$}} \\
\midrule
\tstrut\icoDot\ \textbf{BLiMP} & 0.36 & 0.53 & \textcolor{cnavy}{\textbf{0.98}} & 0.29 & 0.08 & 0.54 & 1.21 & \textcolor{csoftteal}{\textbf{0.81}} \\
\icoDot\ \textbf{ARC-Easy} & \zval & \zval & \textcolor{cnavy}{\textbf{0.86}} & \zval & \zval & 0.31 & 0.86 & \textcolor{csoftteal}{\textbf{0.67}} \\
\icoDot\ \textbf{ARC-Challenge} & 0.07 & 0.22 & \textcolor{cnavy}{\textbf{0.82}} & \zval & \zval & 0.41 & 0.85 & \textcolor{csoftteal}{\textbf{0.73}} \\
\icoDot\ \textbf{PIQA} & \zval & 0.16 & \textcolor{cnavy}{\textbf{0.54}} & 0.15 & 0.08 & 0.53 & 0.58 & \textcolor{csoftteal}{\textbf{0.62}} \\
\icoDot\ \textbf{Social IQA} & 0.01 & \zval & \textcolor{cnavy}{\textbf{0.54}} & 0.08 & 0.02 & 0.48 & 0.54 & \textcolor{csoftteal}{\textbf{0.38}} \\
\bstrut\icoDot\ \textbf{LAMBADA} & \zval & \zval & \textcolor{cnavy}{\textbf{0.03}} & 0.02 & 0.29 & 0.70\rlap{$^{\dagger}$} & 0.04 & \textcolor{csoftteal}{\textbf{0.04}} \\
\bottomrule
\end{tabularx}
\endgroup
\caption[Variance decomposition on the 54-run 20M crossed control]{Variance decomposition on our 54-run 20M $4 \times 4 \times 3$ crossed control, truncated at zero. Est.\ $\hat{\rho}$ and 95\% UB denote interaction share $\sigma_c^2 / (\sigma_c^2 + \sigma_\varepsilon^2)$ and its $95\%$ upper bound, $\dagger$ marks LAMBADA's quantized floor, and Bundled pools four diagonal and six extra runs.}
\label{tab:crossed20m}
\end{table*}

\begin{figure*}[!t]
\centering
\includegraphics[width=\textwidth]{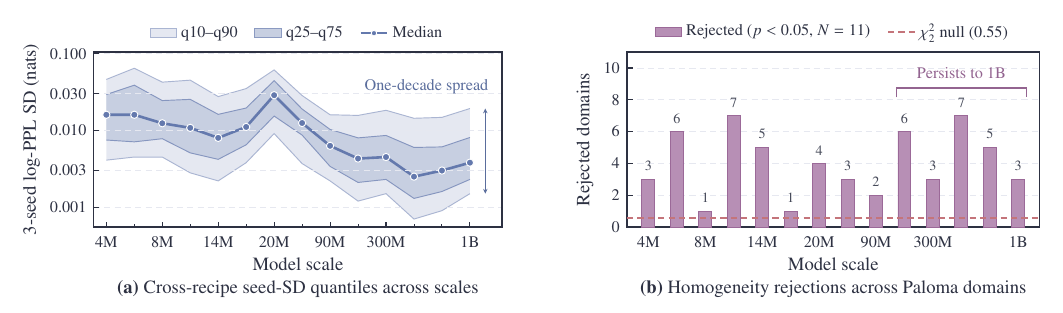}
\caption[Cross-recipe seed-noise quantiles and domain homogeneity rejections across DataDecide scales]{Across $3{,}850$ DataDecide cells, tenth-to-ninetieth percentile three-seed log-perplexity spreads span $7\times$ to $21\times$ in Panel~a, while homogeneity tests at $p < 0.05$ reject a shared noise floor in $3$ to $7$ of $11$ Paloma domains across 150M to 1B in Panel~b.}
\label{fig:hetero}
\end{figure*}

Table~\ref{tab:crossed20m} decomposes our 20M control across $48$ crossed runs and six extra bundled runs. At this scale, marginal spreads $\hat{\sigma}_i$ and $\hat{\sigma}_o$ sit near zero on most tasks, explaining little of total variation. Replicating each seed pair three times shows that remaining cell variance comes largely from hardware nondeterminism $\hat{\sigma}_\varepsilon$: interaction shares $\hat{\rho}$ have a median of $0.05$ with $95\%$ upper bounds below $0.50$ on half the tasks, variation an unreplicated grid would misattribute to $c_r(i, d)$. Crucially, bundled runs $\hat{\sigma}_{\mathrm{bun}}$ sample the same joint $(i, d, \varepsilon)$ law and match total crossed spread $\hat{\sigma}_{\mathrm{all}}$, capturing all-source noise without a full grid or cross-scale extrapolation of 20M shares.

\subsection{Cross-Recipe Variance Heteroscedasticity}
\label{sec:sources-hetero}
Even under bundled seeds at fixed scale, $\sigma_r$ varies substantially across data mixtures. Across all $3{,}850$ cells spanning DataDecide's $14$ scales, $25$ recipes, and $11$ Paloma log-perplexity domains~\cite{magnusson2024paloma,datadecide2025} in Figure~\ref{fig:hetero}a, median $\hat{\sigma}_r$ sits at $0.0080$ to $0.0288$ nats from 4M to 20M before dropping to $0.0043$ at 150M and $0.0025$ to $0.0038$ across 530M to 1B, leaving rank-adjacent mixtures at 4M to 20M only a median $0.5$ to $1.9$ seed standard deviations apart. Holding scale and domain fixed, the cross-recipe variance of $\log \hat{\sigma}_r$ exceeds the three-seed $\chi^2_2$ sampling floor of $0.411$, yielding median deconvolved geometric spreads of $1.54\times$, $1.48\times$, and $1.87\times$ across domains at 4M, 20M, and 150M. On C4-en at 4M, mixtures range from $0.0006$ nats on FineWeb-Edu to $0.0429$ on Dolma1.7 without Reddit, giving a $2.29\times$ spread with $95\%$ bootstrap interval $[1.47, 3.06]$ and $p = 0.005$, while 1B C4-en serves as a null-side control whose variance $0.231 < 0.411$ returns $1.00\times$ at $p = 0.89$. Across all $11$ domains in Figure~\ref{fig:hetero}b, however, recipe dependence persists to 1B, rejecting a shared floor at $p < 0.05$ in $3$ to $7$ domains at every scale from 150M to 1B against $0.55$ expected. Single-source arms thus support only conditional comparisons with the other factor fixed, and crossed grids are needed only for source attribution; standard recipe comparisons need only bundled runs with $\hat{\sigma}_r^2$ estimated per candidate, which Section~\ref{sec:ranking} applies to proxy rankings.

\section{Proxy Recipe Rankings}
\label{sec:ranking}

Armed with per-recipe variances $\hat{\sigma}_r^2$, we ask when few-seed proxy rankings justify scaling up. Pretraining studies often conflate three distinct quantities: \emph{global pairwise transfer accuracy} in ordering recipe pairs between proxy and target scales, \emph{certified pairwise winners} whose proxy gap clears pair-specific noise bounds under multiplicity control, and \emph{top-1 selection loss} on the target model when selecting the top proxy recipe. Moderate global accuracy can coexist with zero certified winners, and higher pairwise agreement need not reduce target top-1 selection loss.

\begin{figure*}[!t]
\centering
\includegraphics[width=\textwidth]{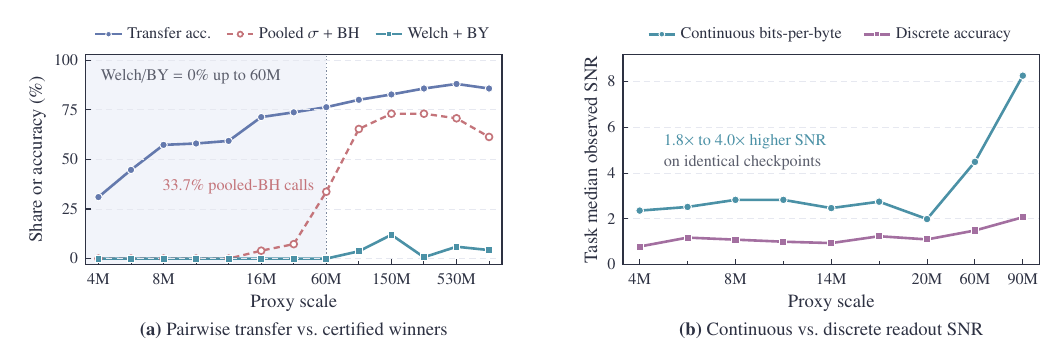}
\caption[Estimand divergence and continuous readout SNR across DataDecide proxy scales]{Across DataDecide's $300$ macro pairs per scale, pairwise transfer climbs smoothly in Panel~a while Welch and Benjamini--Yekutieli testing certifies $0\%$ winners up to 60M and variance pooling claims $33.7\%$ significant pairs. Panel~b shows continuous bits-per-byte lifting observed SNR by $1.8\times$ to $4.0\times$ on identical checkpoints.}
\label{fig:estimands}
\end{figure*}

\subsection{Target-Free Separability and Welch Testing}
\label{sec:ranking-snr}
Consider $R$ candidate recipes at a fixed proxy scale and task, with seed counts $n_r$, sample means $\bar{y}_r$, and sample variances $\hat{\sigma}_r^2$. Because finite-seed estimation error $\hat{\sigma}_r^2 / n_r$ inflates the variance of recipe means $S^2 = \operatorname{Var}(\bar{y}_1, \dots, \bar{y}_R)$, subtracting the average sampling floor yields the target-free deconvolved separability ratio
\begin{equation}
\mathrm{SNR}_{\mathrm{sep}} = \frac{\sqrt{\max\bigl(S^2 - \frac{1}{R}\sum_{r=1}^{R} \hat{\sigma}_r^2 / n_r,\; 0\bigr)}}{\sqrt{\frac{1}{R}\sum_{r=1}^{R} \hat{\sigma}_r^2}}.
\label{eq:snr-sep}
\end{equation}
This ratio truncates at zero when seed jitter exceeds recipe spread, measuring local signal without target runs. On fixed-$n$ panels it matches undeconvolved root-mean-square SNR in rank correlation while correcting variance inflation across unequal seed budgets. For each recipe pair $r, r'$, we form Welch statistics $t_{rr'} = |\bar{y}_r - \bar{y}_{r'}| / \allowbreak \sqrt{\hat{\sigma}_r^2/n_r + \hat{\sigma}_{r'}^2/n_{r'}}$ with Welch--Satterthwaite degrees of freedom $\hat{\nu}_{rr'}$ and apply Benjamini--Yekutieli control~\cite{benjamini2001by} at $q = 0.05$ to two-sided $p$-values across all $\binom{R}{2}$ pairs, accounting for shared-recipe dependence without pooling variances.

\subsection{Estimand Divergence Across Proxy Scales}
\label{sec:ranking-divergence}
At the 150M scale highlighted in DataDecide~\cite{datadecide2025}, our replay of its ${\sim}80\%$ 1B baseline yields $80.2\%$ macro pairwise accuracy for single seeds and $82.7\%$ for three-seed means, and across all $120$ cells spanning $10$ OLMES tasks and $12$ proxy scales, $\mathrm{SNR}_{\mathrm{sep}}$ tracks pairwise transfer at Spearman $r_s = +0.813$ in Figure~\ref{fig:crossstack}a. Across the $300$ macro pairs per scale in Figure~\ref{fig:estimands}a, however, smooth gains in pairwise transfer mask sharp divergence from certified winners and top-1 selection loss. Deconvolved $\mathrm{SNR}_{\mathrm{sep}}$ remains at or below $1.23$ from 4M through 60M before jumping to $2.61$ at 90M and $3.18$ at 150M. Throughout the ${\le}$60M noise-dominated regime, pair-specific Welch and Benjamini--Yekutieli testing certifies $0.0\%$ pairwise winners and peaks at $12.0\%$ at 150M, while variance pooling claims $19.3\%$ under BY and $33.7\%$ under BH at 60M ($65.3\%$ to $73.0\%$ across 90M to 300M). As Table~\ref{tab:estimands} details, higher pairwise accuracy also fails to guarantee a low-loss top pick: realized 1B top-1 loss reaches $4.7$ percentage points at 150M, where the top proxy choice ranks $21$st of $25$ recipes on 1B, against $1.9$ percentage points at 60M and 90M and $0.6$ percentage points at 300M. Re-scoring the same 4M to 90M checkpoints with continuous task-level bits-per-byte in Figure~\ref{fig:estimands}b lifts median observed SNR by $1.8\times$ to $4.0\times$, from $0.79$ at 4M and $2.07$ at 90M on discrete accuracy to $2.36$ and $8.26$. Small-scale noise saturation thus stems largely from quantized zero-one scoring instead of uninformative checkpoints.

\subsection{Cross-Stack Transfer and Scale Shift}
\label{sec:ranking-crossstack}
\begin{figure*}[!t]
\centering
\includegraphics[width=\textwidth]{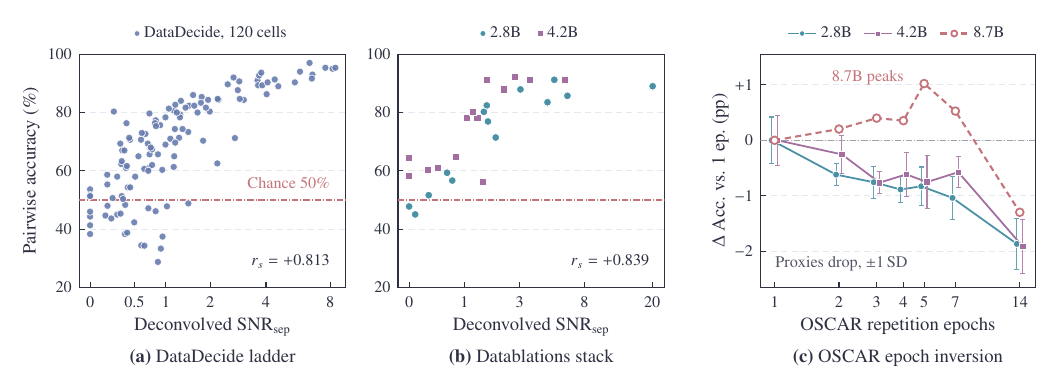}
\caption[Cross-stack validation of target-free separability and OSCAR epoch inversion]{Target-free $\mathrm{SNR}_{\mathrm{sep}}$ tracks pairwise transfer across $120$ DataDecide cells in Panel~a and $28$ single-target Datablations cells in Panel~b, while Panel~c shows five-seed OSCAR proxies dropping monotonically with tight $\pm 1\,\mathrm{SD}$ bars as the 8.7B target peaks at five epochs.}
\label{fig:crossstack}
\end{figure*}

Applying the same $\mathrm{SNR}_{\mathrm{sep}}$ formula to Datablations~\cite{muennighoff2023scaling} across $14$ C4 and OSCAR repetition recipes, five proxy seeds at 2.8B and 4.2B, and $14$ tasks against single-run 8.7B targets yields Spearman $r_s = +0.839$ across all $28$ cells in Figure~\ref{fig:crossstack}b. Splitting by corpus in Table~\ref{tab:estimands}, however, reveals a sharp divergence. C4 reaches $18/21$ and $19/21$ pairwise agreement at modest $\mathrm{SNR}_{\mathrm{sep}}$ values of $0.77$ and $0.47$. On OSCAR, by contrast, seven-epoch proxy scores drop monotonically with tight seed spread in Figure~\ref{fig:crossstack}c, giving higher $\mathrm{SNR}_{\mathrm{sep}}$ of $1.55$ and $1.49$, yet pairwise agreement falls to $9/21$ at both scales because the 8.7B target rises through five epochs. Because Datablations varies repetition epochs on billion-parameter proxies against single-run 8.7B targets with no target-side error bars, this panel tests rank association alone, and OSCAR confirms that high $\mathrm{SNR}_{\mathrm{sep}}$ acts as a necessary noise filter without guaranteeing target alignment. Universal SNR or scale cutoffs are therefore unfounded: experimenters should report $\mathrm{SNR}_{\mathrm{sep}}$ alongside the Welch certified-winner share, and record budget-forced picks lacking pairwise separation as uncertified choices.

\begin{table*}[!t]
\centering
\small
\begingroup
\setlength{\tabcolsep}{2.8pt}
\setlength{\aboverulesep}{0pt}
\setlength{\belowrulesep}{0pt}
\renewcommand{\arraystretch}{1.02}
\newcommand{\tstrut}{\rule{0pt}{2.04ex}}
\newcommand{\bstrut}{\rule[-0.54ex]{0pt}{0pt}}
\begin{tabularx}{\textwidth}{>{\kern3pt}l c r D{0.80} D{1.10} D{1.26} D{1.24} D{0.70} D{0.90}<{\kern3pt}}
\toprule
& \multicolumn{2}{c}{\tstrut\bstrut\textbf{Panel Budget}} & \multicolumn{4}{c}{\textbf{Pairwise Diagnostics \& Testing}} & \multicolumn{2}{c}{\textbf{1B Top-1 Pick}} \\
\cmidrule(lr){2-3} \cmidrule(lr){4-7} \cmidrule(l){8-9}
\tstrut\bstrut\textbf{Suite \& Proxy} & \textbf{Seeds} & \textbf{Pairs} & \textbf{$\mathrm{SNR}_{\mathrm{sep}}$} & \textbf{Transfer \%} & \textbf{Pooled BH \%} & \textbf{Welch+BY \%} & \textbf{Loss} & \textbf{Rank} \\
\midrule
\tstrut\icoDot\ \textbf{DataDecide $\cdot$ 20M} & \seedPill{3}{3} & 300 & 0.77 & 73.7 & 7.3 & \textbf{0.0} & 1.1 & \mbox{7 / 25} \\
\rowcolor{bluerow}\icoDot\ \textbf{DataDecide $\cdot$ 60M} & \seedPill{3}{3} & 300 & 1.23 & 76.3 & \textcolor{crose}{\textbf{33.7}} & \textbf{0.0} & 1.9 & \mbox{11 / 25} \\
\icoDot\ \textbf{DataDecide $\cdot$ 90M} & \seedPill{3}{3} & 300 & 2.61 & 80.0 & 65.3 & 3.7 & 1.9 & \mbox{11 / 25} \\
\rowcolor{bluerow}\icoDot\ \textbf{DataDecide $\cdot$ 150M} & \seedPill{3}{3} & 300 & 3.18 & 82.7 & 73.0 & \textbf{12.0} & \textcolor{crose}{\textbf{4.7}} & \textcolor{crose}{\textbf{\mbox{21 / 25}}} \\
\icoDot\ \textbf{DataDecide $\cdot$ 300M} & \seedPill{3}{3} & 300 & 3.57 & 85.7 & 73.0 & 0.7 & \textcolor{cnavy}{\textbf{0.6}} & \textcolor{cnavy}{\textbf{\mbox{6 / 25}}} \\
\bstrut\icoDot\ \textbf{DataDecide $\cdot$ 530M} & \seedPill{3}{3} & 300 & 2.98 & 88.0 & 70.7 & 6.0 & \textcolor{cnavy}{\textbf{0.6}} & \textcolor{cnavy}{\textbf{\mbox{6 / 25}}} \\
\midrule
\tstrut\icoSq\ \textbf{Datablations C4 $\cdot$ 2.8B} & \seedPill{5}{1} & 21 & 0.77 & \textcolor{cnavy}{\textbf{85.7}} & \dval & \dval & \dval & \dval \\
\rowcolor{bluerow}\icoSq\ \textbf{Datablations OSCAR $\cdot$ 2.8B} & \seedPill{5}{1} & 21 & \textbf{1.55} & \textcolor{crose}{\textbf{42.9}} & \dval & \dval & \dval & \dval \\
\icoSq\ \textbf{Datablations C4 $\cdot$ 4.2B} & \seedPill{5}{1} & 21 & 0.47 & \textcolor{cnavy}{\textbf{90.5}} & \dval & \dval & \dval & \dval \\
\rowcolor{bluerow}\bstrut\icoSq\ \textbf{Datablations OSCAR $\cdot$ 4.2B} & \seedPill{5}{1} & 21 & \textbf{1.49} & \textcolor{crose}{\textbf{42.9}} & \dval & \dval & \dval & \dval \\
\bottomrule
\end{tabularx}
\endgroup
\caption[Quantitative separation of proxy-ranking estimands across DataDecide and Datablations]{Proxy-ranking estimands across DataDecide operating points against 1B and Datablations corpus sub-panels against single-run 8.7B targets. Proxy\sarr Target Seeds list runs per recipe, Top-1 Loss is in 1B percentage points, and dashes mark single-target omissions.}
\label{tab:estimands}
\end{table*}

\section{Related Work and Limitations}
\label{sec:related}

Statistical rigor in machine learning evaluation has progressed from documenting run-to-run instability~\cite{henderson2018matters,nondeterminism2021} to formalizing reporting standards and finite-sample error bars for language models~\cite{dodge2019showyourwork,miller2024errorbars,bowyer2025clt}. To separate the random factors behind score dispersion, \citeauthor{bouthillier2021variance}~\shortcite{bouthillier2021variance} advocated accounting for multiple noise sources across benchmarks, and \citeauthor{dodge2020finetuning}~\shortcite{dodge2020finetuning} used crossed initialization-by-data-order grids to disentangle their effects during fine-tuning.

Turning from evaluation variance to pretraining data curation, small proxy models now guide scaling-law estimation~\cite{choshen2024hitchhiker,bhagia2025ladders} and data-mixture optimization in methods such as DoReMi and RegMix~\cite{xie2023doremi,liu2024regmix}. More recently, \citeauthor{wang2026proxy}~\shortcite{wang2026proxy} showed that hyperparameter changes can flip proxy rankings, while \citeauthor{zhou2026repetition}~\shortcite{zhou2026repetition} found repetition mismatch shifting proxy picks away from target optima.

Closely related are recent multi-seed pretraining studies on stability and proxy selection, notably Datablations~\cite{muennighoff2023scaling}, PolyPythias~\cite{polypythias2025}, Signal and Noise~\cite{signalandnoise2025}, and DataDecide~\cite{datadecide2025}. While these releases establish cross-task proxy correlations, decoupled single-source arms, and multi-seed ladders, they stop short of testing error-bar magnitude calibration and crossed source interactions. As such, none establishes when upstream variance shortcuts remain statistically valid for downstream recipe selection, a gap our work addresses through formal calibration bounds, crossed variance decomposition, and target-free diagnostics.

\paragraph{Limitations.}
\label{sec:limitations}
Three design boundaries define the scope of our findings. Three-seed DataDecide cells carry two degrees of freedom each, sufficing for cross-cell quantiles and homogeneity tests while leaving single-recipe intervals wide, and direct multi-source decomposition is observed only at 20M, 160M, and 1B alongside single-seed 8.7B Datablations targets. Concrete noise magnitudes and scale transitions also reflect fixed optimizer schedules and token budgets such as DataDecide's five-times Chinchilla regime on OLMo. Because hyperparameter tuning~\cite{wang2026proxy} or repetition mismatch~\cite{zhou2026repetition} can shift target alignment and noise floors vary by setup, numeric operating points must be recalibrated on new stacks, and our analysis targets the statistical resolution of experimental designs without revisiting substantive model or recipe comparisons in prior releases.

\section{Conclusion}
\label{sec:conclusion}

Small-scale pretraining can guide billion-parameter decisions reliably only when seed noise is built directly into experimental design. Across four public multi-seed suites and a controlled crossed grid, we show where three common shortcuts break down. Single-run checkpoint spread lacks few-seed certification power and reverses bias across metrics, and single-source or pooled baselines fail to identify per-recipe noise floors at any seed count. Even after target-free separability and dependence-aware Welch testing clear local seed noise and curb uncertified significance claims, high-SNR rankings can still invert under cross-scale shift. Small proxy runs thus cannot serve as deterministic replicas of target-scale pretraining, and reliable scaling decisions require calibrated, per-recipe multi-seed experimental design across scales.

\bibliographystyle{named}
\bibliography{refs}

\begin{thebibliography}{}

\bibitem[\protect\citeauthoryear{Benjamini and
  Yekutieli}{2001}]{benjamini2001by}
Yoav Benjamini and Daniel Yekutieli.
\newblock The control of the false discovery rate in multiple testing under
  dependency.
\newblock {\em The Annals of Statistics}, 29(4):1165--1188, 2001.

\bibitem[\protect\citeauthoryear{Bhagia \bgroup \em et al.\egroup
  }{2025}]{bhagia2025ladders}
Akshita Bhagia, Jiacheng Liu, Alexander Wettig, David Heineman, Oyvind Tafjord,
  Ananya~Harsh Jha, Luca Soldaini, Noah~A. Smith, Dirk Groeneveld, Pang~Wei
  Koh, Jesse Dodge, and Hannaneh Hajishirzi.
\newblock Establishing task scaling laws via compute-efficient model ladders.
\newblock In {\em Conference on Language Modeling (COLM 2025)}, 2025.

\bibitem[\protect\citeauthoryear{Biderman \bgroup \em et al.\egroup
  }{2023}]{biderman2023pythia}
Stella Biderman, Hailey Schoelkopf, Quentin Anthony, Herbie Bradley, Kyle
  O'Brien, Eric Hallahan, Mohammad~Aflah Khan, Shivanshu Purohit, USVSN~Sai
  Prashanth, Edward Raff, Aviya Skowron, Lintang Sutawika, and Oskar van~der
  Wal.
\newblock Pythia: A suite for analyzing large language models across training
  and scaling.
\newblock In {\em Proceedings of the 40th International Conference on Machine
  Learning (ICML 2023)}, volume 202 of {\em Proceedings of Machine Learning
  Research}, pages 2397--2430, 2023.

\bibitem[\protect\citeauthoryear{Bouthillier \bgroup \em et al.\egroup
  }{2021}]{bouthillier2021variance}
Xavier Bouthillier, Pierre Delaunay, Mirko Bronzi, Assya Trofimov, Brennan
  Nichyporuk, Justin Szeto, Naz Sepah, Edward Raff, Kanika Madan, Vikram
  Voleti, Samira Ebrahimi~Kahou, Vincent Michalski, Dmitriy Serdyuk, Tal Arbel,
  Chris Pal, Ga{\"e}l Varoquaux, and Pascal Vincent.
\newblock Accounting for variance in machine learning benchmarks.
\newblock In {\em Proceedings of Machine Learning and Systems 3 (MLSys 2021)},
  pages 747--769, 2021.

\bibitem[\protect\citeauthoryear{Bowyer \bgroup \em et al.\egroup
  }{2025}]{bowyer2025clt}
Sam Bowyer, Laurence Aitchison, and Desi~R. Ivanova.
\newblock Position: Don't use the {CLT} in {LLM} evals with fewer than a few
  hundred datapoints.
\newblock In {\em Proceedings of the 42nd International Conference on Machine
  Learning (ICML 2025), Position Paper Track}, 2025.

\bibitem[\protect\citeauthoryear{Choshen \bgroup \em et al.\egroup
  }{2025}]{choshen2024hitchhiker}
Leshem Choshen, Yang Zhang, and Jacob Andreas.
\newblock A hitchhiker's guide to scaling law estimation.
\newblock In {\em Proceedings of the 42nd International Conference on Machine
  Learning (ICML 2025)}, 2025.

\bibitem[\protect\citeauthoryear{Dodge \bgroup \em et al.\egroup
  }{2019}]{dodge2019showyourwork}
Jesse Dodge, Suchin Gururangan, Dallas Card, Roy Schwartz, and Noah~A. Smith.
\newblock Show your work: Improved reporting of experimental results.
\newblock In {\em Proceedings of the 2019 Conference on Empirical Methods in
  Natural Language Processing and the 9th International Joint Conference on
  Natural Language Processing (EMNLP-IJCNLP)}, pages 2185--2194, 2019.

\bibitem[\protect\citeauthoryear{Dodge \bgroup \em et al.\egroup
  }{2020}]{dodge2020finetuning}
Jesse Dodge, Gabriel Ilharco, Roy Schwartz, Ali Farhadi, Hannaneh Hajishirzi,
  and Noah~A. Smith.
\newblock Fine-tuning pretrained language models: Weight initializations, data
  orders, and early stopping.
\newblock arXiv preprint arXiv:2002.06305, 2020.

\bibitem[\protect\citeauthoryear{Gu \bgroup \em et al.\egroup
  }{2025}]{gu2025olmes}
Yuling Gu, Oyvind Tafjord, Bailey Kuehl, Dany Haddad, Jesse Dodge, and Hannaneh
  Hajishirzi.
\newblock {OLMES}: A standard for language model evaluations.
\newblock In {\em Findings of the Association for Computational Linguistics:
  NAACL 2025}, pages 5020--5048, 2025.

\bibitem[\protect\citeauthoryear{Heineman \bgroup \em et al.\egroup
  }{2025}]{signalandnoise2025}
David Heineman, Valentin Hofmann, Ian Magnusson, Yuling Gu, Noah~A. Smith,
  Hannaneh Hajishirzi, Kyle Lo, and Jesse Dodge.
\newblock Signal and noise: A framework for reducing uncertainty in language
  model evaluation.
\newblock In {\em The Thirty-ninth Annual Conference on Neural Information
  Processing Systems (NeurIPS 2025)}, 2025.

\bibitem[\protect\citeauthoryear{Henderson \bgroup \em et al.\egroup
  }{2018}]{henderson2018matters}
Peter Henderson, Riashat Islam, Philip Bachman, Joelle Pineau, Doina Precup,
  and David Meger.
\newblock Deep reinforcement learning that matters.
\newblock In {\em Proceedings of the Thirty-Second AAAI Conference on
  Artificial Intelligence (AAAI 2018)}, pages 3207--3214, 2018.

\bibitem[\protect\citeauthoryear{Hoffmann \bgroup \em et al.\egroup
  }{2022}]{hoffmann2022chinchilla}
Jordan Hoffmann, Sebastian Borgeaud, Arthur Mensch, Elena Buchatskaya, Trevor
  Cai, Eliza Rutherford, Diego de~Las~Casas, Lisa~Anne Hendricks, Johannes
  Welbl, Aidan Clark, Thomas Hennigan, Eric Noland, Katherine Millican, George
  van~den Driessche, Bogdan Damoc, Aurelia Guy, Simon Osindero, Kar{\'e}n
  Simonyan, Erich Elsen, Oriol Vinyals, Jack~W. Rae, and Laurent Sifre.
\newblock An empirical analysis of compute-optimal large language model
  training.
\newblock In {\em Advances in Neural Information Processing Systems 35 (NeurIPS
  2022)}, pages 30016--30030, 2022.

\bibitem[\protect\citeauthoryear{Liu \bgroup \em et al.\egroup
  }{2025}]{liu2024regmix}
Qian Liu, Xiaosen Zheng, Niklas Muennighoff, Guangtao Zeng, Longxu Dou, Tianyu
  Pang, Jing Jiang, and Min Lin.
\newblock {RegMix}: Data mixture as regression for language model pre-training.
\newblock In {\em The Thirteenth International Conference on Learning
  Representations (ICLR 2025)}, 2025.

\bibitem[\protect\citeauthoryear{Magnusson \bgroup \em et al.\egroup
  }{2024}]{magnusson2024paloma}
Ian Magnusson, Akshita Bhagia, Valentin Hofmann, Luca Soldaini, Ananya~Harsh
  Jha, Oyvind Tafjord, Dustin Schwenk, Evan~Pete Walsh, Yanai Elazar, Kyle Lo,
  Dirk Groeneveld, Iz~Beltagy, Hannaneh Hajishirzi, Noah~A. Smith, Kyle
  Richardson, and Jesse Dodge.
\newblock Paloma: A benchmark for evaluating language model fit.
\newblock In {\em Advances in Neural Information Processing Systems 37 (NeurIPS
  2024), Datasets and Benchmarks Track}, 2024.

\bibitem[\protect\citeauthoryear{Magnusson \bgroup \em et al.\egroup
  }{2025}]{datadecide2025}
Ian Magnusson, Nguyen Tai, Ben Bogin, David Heineman, Jena~D. Hwang, Luca
  Soldaini, Akshita Bhagia, Jiacheng Liu, Dirk Groeneveld, Oyvind Tafjord,
  Noah~A. Smith, Pang~Wei Koh, and Jesse Dodge.
\newblock {DataDecide}: How to predict best pretraining data with small
  experiments.
\newblock In {\em Proceedings of the 42nd International Conference on Machine
  Learning (ICML 2025)}, 2025.

\bibitem[\protect\citeauthoryear{Miller}{2024}]{miller2024errorbars}
Evan Miller.
\newblock Adding error bars to evals: A statistical approach to language model
  evaluations.
\newblock arXiv preprint arXiv:2411.00640, 2024.

\bibitem[\protect\citeauthoryear{Muennighoff \bgroup \em et al.\egroup
  }{2023}]{muennighoff2023scaling}
Niklas Muennighoff, Alexander~M. Rush, Boaz Barak, Teven Le~Scao, Aleksandra
  Piktus, Nouamane Tazi, Sampo Pyysalo, Thomas Wolf, and Colin Raffel.
\newblock Scaling data-constrained language models.
\newblock In {\em Advances in Neural Information Processing Systems 36 (NeurIPS
  2023)}, pages 50358--50376, 2023.

\bibitem[\protect\citeauthoryear{Searle \bgroup \em et al.\egroup
  }{1992}]{searle1992variance}
Shayle~R. Searle, George Casella, and Charles~E. McCulloch.
\newblock {\em Variance Components}.
\newblock Wiley, 1992.

\bibitem[\protect\citeauthoryear{Spearman}{1904}]{spearman1904}
Charles Spearman.
\newblock The proof and measurement of association between two things.
\newblock {\em The American Journal of Psychology}, 15(1):72--101, 1904.

\bibitem[\protect\citeauthoryear{Summers and
  Dinneen}{2021}]{nondeterminism2021}
Cecilia Summers and Michael~J. Dinneen.
\newblock Nondeterminism and instability in neural network optimization.
\newblock In {\em Proceedings of the 38th International Conference on Machine
  Learning (ICML 2021)}, volume 139 of {\em Proceedings of Machine Learning
  Research}, pages 9913--9922, 2021.

\bibitem[\protect\citeauthoryear{van~der Wal \bgroup \em et al.\egroup
  }{2025}]{polypythias2025}
Oskar van~der Wal, Pietro Lesci, Max M{\"u}ller-Eberstein, Naomi Saphra, Hailey
  Schoelkopf, Willem Zuidema, and Stella Biderman.
\newblock {PolyPythias}: Stability and outliers across fifty language model
  pre-training runs.
\newblock In {\em The Thirteenth International Conference on Learning
  Representations (ICLR 2025)}, 2025.

\bibitem[\protect\citeauthoryear{Walsh \bgroup \em et al.\egroup
  }{2025}]{olmo2025}
Evan~Pete Walsh, Luca Soldaini, Dirk Groeneveld, Kyle Lo, Shane Arora, Akshita
  Bhagia, Yuling Gu, Shengyi Huang, Matt Jordan, Nathan Lambert, Dustin
  Schwenk, Oyvind Tafjord, Taira Anderson, David Atkinson, Faeze Brahman,
  Christopher Clark, Pradeep Dasigi, Nouha Dziri, Allyson Ettinger, Michal
  Guerquin, David Heineman, Hamish Ivison, Pang~Wei Koh, Jiacheng Liu, Saumya
  Malik, William Merrill, Lester James~V. Miranda, Jacob Morrison, Tyler
  Murray, Crystal Nam, Jake Poznanski, Valentina Pyatkin, Aman Rangapur,
  Michael Schmitz, Sam Skjonsberg, David Wadden, Christopher Wilhelm, Michael
  Wilson, Luke Zettlemoyer, Ali Farhadi, Noah~A. Smith, and Hannaneh
  Hajishirzi.
\newblock 2 {OLMo} 2 {F}urious ({COLM}'s {V}ersion).
\newblock In {\em Conference on Language Modeling (COLM 2025)}, 2025.

\bibitem[\protect\citeauthoryear{Wang \bgroup \em et al.\egroup
  }{2026}]{wang2026proxy}
Jiachen~T. Wang, Tong Wu, Kaifeng Lyu, James Zou, Dawn Song, Ruoxi Jia, and
  Prateek Mittal.
\newblock Can small training runs reliably guide data curation? {R}ethinking
  proxy-model practice.
\newblock In {\em The Fourteenth International Conference on Learning
  Representations (ICLR 2026)}, 2026.

\bibitem[\protect\citeauthoryear{Xie \bgroup \em et al.\egroup
  }{2023}]{xie2023doremi}
Sang~Michael Xie, Hieu Pham, Xuanyi Dong, Nan Du, Hanxiao Liu, Yifeng Lu, Percy
  Liang, Quoc~V. Le, Tengyu Ma, and Adams~Wei Yu.
\newblock {DoReMi}: Optimizing data mixtures speeds up language model
  pretraining.
\newblock In {\em Advances in Neural Information Processing Systems 36 (NeurIPS
  2023)}, 2023.

\bibitem[\protect\citeauthoryear{Zhao \bgroup \em et al.\egroup
  }{2026}]{tencent2026}
Yang Zhao, Jiahao Lu, Bin Huang, Guhua Zhang, and Jie Zhou.
\newblock Most {T}ransformer modifications still do not transfer at 1-3{B}: A
  2020-2026 update to {Narang} et al. (2021) with downstream evaluation and a
  noise floor.
\newblock arXiv preprint arXiv:2605.20798, 2026.

\bibitem[\protect\citeauthoryear{Zhou \bgroup \em et al.\egroup
  }{2026}]{zhou2026repetition}
Kevin Zhou, Lisa Alazraki, Kris Cao, and Marek Rei.
\newblock Repetition mismatch: Why data mixture experiments don't scale and how
  to fix them.
\newblock In {\em Proceedings of the 2026 Conference on Empirical Methods in
  Natural Language Processing (EMNLP 2026)}, pages 39070--39088, 2026.

\end{thebibliography}

\clearpage
\appendix
\newcommand{\tstrut}{\rule{0pt}{2.05ex}}
\newcommand{\bstrut}{\rule[-0.54ex]{0pt}{0pt}}
\setcounter{table}{0}
\setcounter{figure}{0}
\setcounter{equation}{0}
\renewcommand{\thetable}{S\arabic{table}}
\renewcommand{\thefigure}{S\arabic{figure}}
\renewcommand{\theequation}{S\arabic{equation}}
\renewcommand{\theHtable}{S\arabic{table}}
\renewcommand{\theHfigure}{S\arabic{figure}}
\renewcommand{\theHequation}{S\arabic{equation}}

\twocolumn[
  \begin{center}
    {\LARGE\bfseries Technical Appendix\par}
    \vspace{1.6ex}
  \end{center}
]

\noindent This Technical Appendix provides complete mathematical proofs, finite-sample Monte-Carlo calibrations, all-scale empirical tables, release-hygiene checks, and reproducibility details accompanying Sections~\ref{sec:intro}--\ref{sec:conclusion}:
\begin{itemize}[label=\icoBull, leftmargin=*, labelsep=0.45em, itemsep=1.5pt, topsep=3pt, parsep=0pt]
\item \textbf{Appendix~\ref{app:setup}} details the four public multi-seed suites, our 54-run 20M crossed grid, declared dataset constraints, terminology, and reproducibility details (Section~\ref{sec:setup}, Table~\ref{tab:testbeds}).
\item \textbf{Appendix~\ref{app:t1}} gives the proof of Proposition~\ref{prop:t1-bound}, the arithmetic of Corollary~\ref{cor:t1-n3}, finite-sample Monte-Carlo calibration, leave-one-seed-out checks, and full 14-scale discrete-accuracy and corrected continuous log-perplexity tables (Section~\ref{sec:proxy}, Figure~\ref{fig:proxy}).
\item \textbf{Appendix~\ref{app:t2}} provides per-task 1B single-source equivalence intervals, exact $F$-interval power tables, and the proof of Remark~\ref{rem:t2-nonid} (Section~\ref{sec:sources-nonid}).
\item \textbf{Appendix~\ref{app:crossed}} documents the PolyPythias 160M decoupled evaluation and our 54-run 20M $4 \times 4 \times 3$ crossed and bundled control runs (Section~\ref{sec:sources-crossed}, Table~\ref{tab:crossed20m}).
\item \textbf{Appendix~\ref{app:atlas}} reports the complete 3{,}850-cell $\sigma$ atlas across 14 scales, recipe-heterogeneity deconvolution, domain homogeneity tests, and 10-seed PolyPythias checks (Section~\ref{sec:sources-hetero}, Figure~\ref{fig:hetero}).
\item \textbf{Appendix~\ref{app:t3}} presents all-scale pairwise transfer, top-$k$ regret, hierarchical measurement-error modeling, deconvolved $\mathrm{SNR}_{\mathrm{sep}}$ intervals, multiplicity and pooling comparisons, 4M rank-inversion ablations, the nine-metric continuous readout panel, and the cross-stack Datablations 28-cell protocol (Section~\ref{sec:ranking}, Table~\ref{tab:estimands}, Figures~\ref{fig:estimands}--\ref{fig:crossstack}).
\item \textbf{Appendix~\ref{app:case}} documents our directory--model consistency filter on PolyPythias and the 1{,}095 mislabeled \texttt{lambada\_\allowbreak openai} files excluded at 410M.
\end{itemize}

\section{Extended Setup, Declared Constraints, and Reproducibility}
\label{app:setup}

\begin{table*}[!t]
\centering
\small
\begingroup
\supptabsetup
\begin{tabularx}{\textwidth}{A{0.76} A{1.50} C{0.52} A{1.22}}
\toprule
\tstrut\bstrut\textbf{Testbed} & \textbf{Contents \& Evaluation Readouts} & \textbf{Volume} & \textbf{Declared Dataset Constraints} \\
\midrule
\tstrut\icoDot\ \textbf{DataDecide}~\cite{datadecide2025} & Per-seed, per-step scores on 10 OLMES accuracy benchmarks and 11 Paloma log-perplexity domains across 14 scales (4M--1B) $\times$ 25 data mixtures $\times$ 3 bundled seeds (plus task-level continuous re-evaluations up to 300M) & 1.41M rows & 750M grid stops at 41\% of token budget; seeds bundle initialization and data order; 6M Paloma trajectory grid has 24 recipes with $\ge 4$ common steps \\[2pt]
\icoDot\ \textbf{Signal \& Noise}~\cite{signalandnoise2025} & 1B OLMo-2 runs on one reference mixture: 10 initialization-only runs, 9 data-order-only runs, and 1 densely evaluated run across 19 tasks (27 primary and bits-per-byte readouts) & 20 runs & Initialization arm (to step 81k) and data-order arm (to step 71.5k) have misaligned step grids; both truncated to common step $\le 69{,}000$ \\[2pt]
\icoDot\ \textbf{PolyPythias}~\cite{polypythias2025} & Public evaluation JSONs across 5 Pythia scales (14M--410M) $\times$ 10 bundled seeds, plus released 160M weights for 3 initialization-only and 3 order-only runs & 56 runs & Uneven checkpoint coverage across tasks; 1{,}095 released \texttt{pythia-410m} \texttt{lambada\_\allowbreak openai} files carry label--config mismatches (Appendix~\ref{app:case}) \\[2pt]
\icoSq\ \textbf{Datablations}~\cite{muennighoff2023scaling} & GPT-2 scaling runs across 7 C4 and 7 OSCAR token-repetition epoch settings: 5 proxy seeds per recipe at 2.8B (55B tokens) and 4.2B (84B tokens) against matched single-run 8.7B (178B tokens) targets across 14 tasks $\times$ 6 shots & 1{,}530 CSVs (154 runs) & Target 8.7B tier provides one run per recipe (no target-side cross-seed error bars); proxy seeds bundle initialization and data order \\[2pt]
\rowcolor{oursbg}\tstrut\bstrut\icoDot\ \textbf{Crossed Grid $\cdot$ Ours} & Controlled 20M OLMo $4 \times 4 \times 3$ initialization-by-order grid with three identical-seed hardware reruns per cell plus 6 extra bundled runs (10 bundled runs counting 4 grid-diagonal cells), scored on 6 benchmarks & 54 runs & Single scale (20M, 1.91B tokens); \texttt{lambada\_\allowbreak openai} sits near the quantized exact-match accuracy floor at 20M \\
\bottomrule
\end{tabularx}
\endgroup
\caption[Summary of the four public multi-seed pretraining suites and our 54-run 20M crossed control]{Summary of the four public multi-seed pretraining suites and our 54-run 20M crossed control corresponding to Section~\ref{sec:setup} and Table~\ref{tab:testbeds}, together with the dataset constraints inherited by downstream analyses.}
\label{tab:assets}
\end{table*}

\paragraph{Declared dataset constraints.}
Five properties of the public releases govern our statistical protocol and are enforced uniformly across Table~\ref{tab:assets}. First, \emph{budget truncation at 750M}: DataDecide aligns evaluation grids to each recipe's three-seed common steps, and at 750M that grid terminates near $31$B tokens ($41\%$ of the nominal $75$B budget). We therefore flag 750M in per-scale tables and exclude it from the primary 12-scale (120-cell) cross-scale transfer correlation in Section~\ref{sec:ranking-divergence}, whereas all scales $\le 530$M and 1B are evaluated at full budget. Second, \emph{bundled seed streams}: DataDecide's training launcher passes a single integer seed per run into the OLMo trainer, deriving both weight initialization and shard ordering jointly, so source attribution requires decoupled or crossed designs (Appendices~\ref{app:t2}--\ref{app:crossed}). Third, \emph{step-grid alignment on Signal \& Noise}: because the 1B initialization arm runs to step $81{,}000$ and the data-order arm to $71{,}500$, we truncate both arms to common step $\le 69{,}000$ (${\approx}5\times$ Chinchilla) and define each run's terminal score as the mean of its last three common checkpoints. Fourth, \emph{PolyPythias file hygiene}: our parser checks that each evaluation file's \texttt{lm-eval} model subdirectory matches its enclosing seed directory, excluding $1{,}095$ mislabeled \texttt{pythia-\allowbreak 410m} \texttt{lambada\_\allowbreak openai} files whose model identifier points to the base checkpoint (confirmed via \texttt{config.\allowbreak model\_\allowbreak args} inspection; Appendix~\ref{app:case}). Fifth, \emph{single-run 8.7B targets in Datablations}: each matched $(\text{corpus}, \text{epoch})$ configuration at 8.7B has one released training run, restricting Datablations comparisons to pairwise rank association rather than target-certified winner shares (Appendix~\ref{app:t3-e7}).

\begin{table*}[!t]
\centering
\small
\begingroup
\supptabsetup
\begin{tabularx}{\textwidth}{A{0.78} A{1.70} C{0.52}}
\toprule
\tstrut\bstrut\textbf{Term / Estimand} & \textbf{Definition} & \textbf{Section Ref.} \\
\midrule
\tstrut\textbf{Checkpoint-spread proxy $x$} & Relative standard deviation across a single run's final $m$ saved checkpoints & Section~3 \\
\textbf{Cross-seed spread $y, \sigma_r$} & True or sample outcome dispersion across $n$ independent pretraining seeds for recipe $r$ & Sections~2--3 \\
\textbf{Arm} & Experimental condition varying a specific random-source subset (init-only, order-only, bundled, crossed) & Sections~2, 4 \\
\textbf{Cell} & Single $(\text{scale}, \text{recipe}, \text{task/domain})$ or $(\text{scale}, \text{task})$ evaluation unit, as specified per analysis & Sections~3--5 \\
\bstrut\textbf{Readout} & Metric family used to score identical checkpoints (e.g., discrete zero-one accuracy vs.\ continuous bpb or log-PPL) & Sections~3.2, 5.2 \\
\rowcolor{ourslight}\tstrut\textbf{Deconvolved $\mathrm{SNR}_{\mathrm{sep}}$} & Target-free ratio $\sqrt{\max(S^2 - R^{-1}\sum_r \hat{\sigma}_r^2/n_r, 0)} / \sqrt{R^{-1}\sum_r \hat{\sigma}_r^2}$ removing finite-seed inflation & Section~5.1, Eq.~(3) \\
\rowcolor{ourslight}\bstrut\textbf{Welch certified-winner share} & Fraction of $\binom{R}{2}$ recipe pairs significant under two-sided Welch--Satterthwaite $t$-tests with BY control~\cite{benjamini2001by} ($q{=}0.05$) & Sections~5.1--5.2 \\
\bottomrule
\end{tabularx}
\endgroup
\caption{Terminology and statistical estimands used across the main text and this Technical Appendix.}
\label{tab:terms}
\end{table*}

\paragraph{Reproducibility and compute statement.}
All four external suites are publicly available at pinned revisions:
\begin{itemize}[label=\icoBull, leftmargin=*, labelsep=0.45em, itemsep=1pt, topsep=2pt, parsep=0pt, before=\raggedright]
\item \textbf{DataDecide:} \texttt{allenai/\allowbreak DataDecide-\allowbreak eval-\allowbreak results} (\texttt{9919b5a}) and \texttt{allenai/\allowbreak DataDecide-\allowbreak ppl-\allowbreak results} (\texttt{c4a9fa3}).
\item \textbf{Signal \& Noise:} \texttt{allenai/\allowbreak signal-\allowbreak and-\allowbreak noise} (\texttt{random\_\allowbreak seeds} arm and continuous DataDecide re-evaluations).
\item \textbf{PolyPythias:} \texttt{EleutherAI/\allowbreak polypythias-\allowbreak evals} (\texttt{0ed1e408}, 2026-08-13 snapshot with filtering in Appendix~\ref{app:case}).
\item \textbf{Datablations:} \texttt{Muennighoff/\allowbreak datablations} (\texttt{rankeval} release; $1{,}530$ CSVs across $255$ runs).
\end{itemize}
All statistical analyses, HME fits, and table/figure scripts run on CPU and are provided in the companion reproducibility archive, where \texttt{reproduce.sh} recomputes downstream estimates and checks pre-aggregated summaries offline while \texttt{code/pipeline/} rebuilds the derived layer from the pinned public releases. Our self-run 54-run 20M control in Appendix~\ref{app:crossed} ($48$ runs for the $4 \times 4 \times 3$ crossed grid plus $6$ extra bundled runs at $1.91$B tokens per run) required approximately $200$ single-GPU A100-40GB hours.

\paragraph{Ethical statement.}
This study audits statistical experimental design on publicly released language-model evaluation suites and small 20M-parameter pretraining controls trained on public corpora. It involves no human subjects, crowdworker annotation, personally identifiable information, or deployment of frontier generative models. Documenting the release-level file-labeling mismatch in Appendix~\ref{app:case} is intended constructively to prevent silent zero-variance artifacts in downstream variance analyses.

\section{Checkpoint-Spread Proxies: Proofs, Calibration, and Perplexity Detrending}
\label{app:t1}

\begin{figure*}[!t]
\centering
\includegraphics[width=\textwidth]{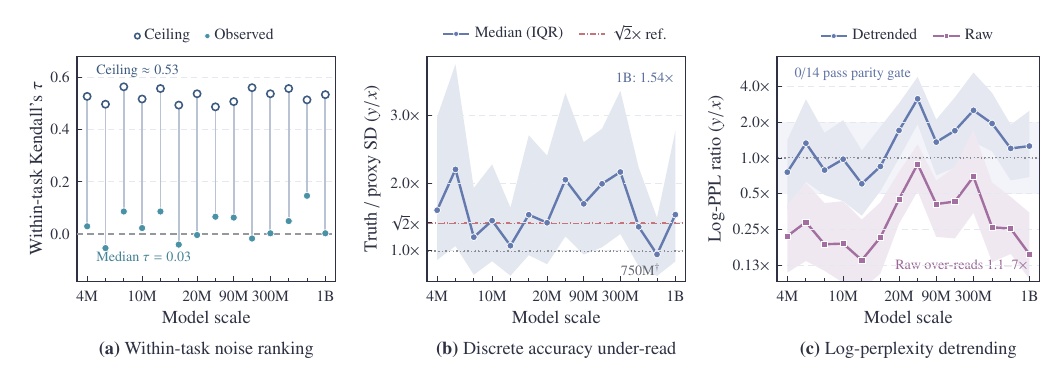}
\caption{Three-panel diagnostic of the within-run checkpoint-spread proxy supplementing Section~\ref{sec:proxy} and Figure~\ref{fig:proxy}. \textbf{Panel a:} ranking recipes by their noise within a fixed task sits near chance (median Kendall's $\tau = 0.03$), while even an oracle proxy against 3-seed ground truth is capped near $\tau \approx 0.53$ (Section~\ref{app:t1-ranking}). \textbf{Panel b:} on discrete accuracy readouts, checkpoint spread underestimates 3-seed noise at every full-budget scale (median $y/x = 1.47\times$ raw, $1.61\times$ bias-corrected; 750M$^{\dagger}$ terminates at $41\%$ of nominal budget; Section~\ref{app:t1-port}). \textbf{Panel c:} on continuous Paloma log-perplexity ($3{,}839$ usable cells), raw checkpoint spread overestimates seed noise by $1.1\times$ to $7\times$ ($y/x = 0.14$ to $0.89$); under textbook linear-fit residual standard deviations with $m - 2$ degrees of freedom, $0/14$ scales satisfy our joint parity and twofold-band calibration criterion, with 750M and 1B landing at median ratios $1.21$ and $1.26$ above parity (Section~\ref{app:t1-ppl}).}
\label{fig:t1-panels}
\end{figure*}

\subsection{Home-Setting 1B Replication}
\label{app:t1-home}

\begin{table*}[t]
\centering
\small
\begingroup
\supptabsetup
\begin{tabularx}{\textwidth}{l l C{0.76} C{1.06} C{1.06} C{1.06} C{1.06}}
\toprule
& & & \multicolumn{2}{c}{\tstrut\bstrut\textbf{Raw-Space Fit}} & \multicolumn{2}{c}{\textbf{Log-Space Fit}} \\
\cmidrule(lr){4-5} \cmidrule(l){6-7}
\tstrut\bstrut\textbf{Single-Source Arm} & \textbf{Metric Family} & \textbf{Tasks $k$} & \textbf{$R$ (raw)} & \textbf{$R^2$ (raw)} & \textbf{$R$ (log)} & \textbf{$R^2$ (log)} \\
\midrule
\rowcolor{bluerow}\tstrut\textbf{Initialization-only} (10 runs) & Primary accuracy-like & 9  & 0.996 & 0.992 & 0.902 & \textcolor{cnavy}{\textbf{0.814}} \\
\textbf{Initialization-only} (10 runs) & Continuous bits-per-byte & 18 & 0.953 & 0.908 & 0.762 & 0.581 \\
\rowcolor{bluerow}\textbf{Data-order-only} (9 runs)      & Primary accuracy-like & 9  & 0.991 & 0.981 & 0.939 & \textcolor{cnavy}{\textbf{0.882}} \\
\bstrut\textbf{Data-order-only} (9 runs)      & Continuous bits-per-byte & 18 & 0.951 & 0.904 & 0.779 & 0.607 \\
\bottomrule
\end{tabularx}
\endgroup
\caption[Home-setting replication of the checkpoint-spread proxy]{Home-setting replication of the checkpoint-spread proxy on 1B Signal \& Noise~\cite{signalandnoise2025} by random-source arm and metric space, accompanying Section~\ref{sec:proxy-bias} (pooled primary calibration ratio median $y/x = 0.98$).}
\label{tab:t1a}
\end{table*}

\begin{table*}[!t]
\centering
\small
\begingroup
\supptabsetup
\setlength{\tabcolsep}{3.0pt}
\begin{tabularx}{\textwidth}{l C{0.58} C{0.88} C{0.86} C{1.64} C{1.02} C{1.02}}
\toprule
& \multicolumn{4}{c}{\tstrut\bstrut\textbf{Evaluation Protocol Specification}} & \multicolumn{2}{c}{\textbf{Log-Space Fit}} \\
\cmidrule(lr){2-5} \cmidrule(l){6-7}
\tstrut\bstrut\textbf{Protocol Variant} & \textbf{Tasks} & \textbf{Window} & \textbf{Target} & \textbf{Truncation} & \textbf{Init $R^2$} & \textbf{Order $R^2$} \\
\midrule
\tstrut Signal \& Noise Fig.~7 (published) & 8 & Last 20 & Last 20 & \nval & 0.82 & 0.86 \\
Exact log-space re-implementation & 8 & Last 20 & Last 20 & \nval & 0.82 & 0.84 \\
\quad $+$ Ninth task (\texttt{copycolors}) & 9 & Last 20 & Last 20 & \nval & 0.93 & 0.90 \\
\quad $+$ Last-30 checkpoint window & 8 & Last 30 & Last 20 & \nval & 0.87 & 0.76 \\
\quad $+$ Last-3 target smoothing & 8 & Last 20 & Last 3 & \nval & 0.84 & 0.85 \\
\bstrut\quad $+$ Common-step truncation & 8 & Last 20 & Last 20 & Step $\le 69{,}000$ & 0.60 & 0.84 \\
\midrule
\rowcolor{oursbg}\tstrut\bstrut\textbf{This paper's harmonized protocol (Table~\ref{tab:t1a})} & \textbf{9} & \textbf{Last 30} & \textbf{Last 3} & \textbf{Step $\le 69{,}000$} & \textcolor{cnavy}{\textbf{0.81}} & \textcolor{cnavy}{\textbf{0.88}} \\
\bottomrule
\end{tabularx}
\endgroup
\caption[Stepwise protocol alignment on 1B Signal and Noise]{Stepwise alignment between Figure~7 of \citeauthor{signalandnoise2025}~\shortcite{signalandnoise2025} and our harmonized common-step protocol on 1B Signal \& Noise.}
\label{tab:t1-align}
\end{table*}

For each 1B run on Signal \& Noise, $x$ is the relative standard deviation across the run's final $m = 30$ checkpoints on a $500$-step evaluation grid, and $y$ is the cross-run relative standard deviation of terminal scores within the corresponding arm (Tables~\ref{tab:t1a}--\ref{tab:t1-align}). Re-implementing the exact 8-task, last-20-checkpoint log-space protocol of \citeauthor{signalandnoise2025}~\shortcite{signalandnoise2025} reproduces $R^2 = 0.82$ and $0.84$ against published $0.82$ and $0.86$. Raw-space $R^2 \approx 0.99$ is heavily leveraged by one high-variance task (\texttt{copycolors}, whose spread exceeds other tasks by ${\sim}7\times$): removing \texttt{copycolors} lowers raw/log $R^2$ on the initialization arm to $0.40 / 0.26$ ($0.69 / 0.73$ on data order).

\subsection{Porting to DataDecide Discrete Accuracy}
\label{app:t1-port}

Across DataDecide's $14$ scales $\times$ $25$ recipes, $x$ is computed from the default seed's final $m = \max(3,\allowbreak \min(5,\allowbreak \lfloor \text{grid}/2 \rfloor))$ common checkpoints and $y$ from the three-seed final scores across the $10$ OLMES accuracy benchmarks ($350$ recipe--scale correlation cells; $3{,}497 = 3{,}500 - 3$ non-degenerate task--recipe--scale magnitude cells after excluding three exact-zero cells at 1B \texttt{arc\_\allowbreak challenge} and 4M \texttt{boolq}/\texttt{piqa}). Table~\ref{tab:t1b} reports per-scale cross-task correlations, three-seed ideal-proxy Monte-Carlo ceilings, de-attenuated $\hat{\lambda}$ estimates, and raw/corrected $y/x$ ratios. Pooled across all $3{,}497$ cells, median $y/x$ is $1.47\times$ raw and $1.61\times$ after median-basis log-$\chi^2$ correction, placing $53.9\%$ of cells in $[0.5, 2]$ versus $67.9\%$ for an ideal proxy at matching degrees of freedom.

\begin{table*}[!t]
\centering
\small
\begingroup
\supptabsetup
\begin{tabularx}{\textwidth}{l C{0.92} C{1.02} C{1.34} C{0.86} C{0.86}}
\toprule
& \multicolumn{3}{c}{\tstrut\bstrut\textbf{Cross-Task Correlation Porting ($350$ Cells)}} & \multicolumn{2}{c}{\textbf{Magnitude Ratio $y/x$ ($3{,}497$ Cells)}} \\
\cmidrule(lr){2-4} \cmidrule(l){5-6}
\tstrut\bstrut\textbf{Scale} & \textbf{Median $R_{\log}$} & \textbf{Ideal 3-Seed Ceiling} & \textbf{De-attenuated $\hat{\lambda}$ [95\% CI]} & \textbf{Median Raw} & \textbf{Median Corr.} \\
\midrule
\tstrut 4M   & 0.74 & 0.80 & 0.92 [0.79, 1.04] & 1.60 & 1.60 \\
6M   & 0.54 & 0.79 & 0.69 [0.57, 0.90] & 2.21 & 2.21 \\
8M   & 0.62 & 0.79 & 0.79 [0.54, 0.94] & 1.20 & 1.32 \\
10M  & 0.76 & 0.82 & 0.92 [0.69, 1.03] & 1.45 & 1.59 \\
14M  & 0.70 & 0.82 & 0.86 [0.65, 0.97] & 1.08 & 1.18 \\
16M  & 0.75 & 0.79 & 0.95 [0.82, 1.00] & 1.53 & 1.69 \\
20M  & 0.74 & 0.78 & 0.94 [0.80, 1.06] & 1.42 & 1.56 \\
\rowcolor{bluerow}\textbf{60M}  & 0.77 & 0.75 & 1.00$^*$ [0.89, 1.11] & \textbf{2.05} & \textbf{2.26} \\
90M  & 0.66 & 0.71 & 0.93 [0.75, 1.08] & 1.70 & 1.87 \\
\rowcolor{bluerow}\textbf{150M} & 0.68 & 0.73 & 0.93 [0.80, 1.10] & \textbf{1.99} & \textbf{2.19} \\
300M & 0.68 & 0.72 & 0.95 [0.76, 1.09] & 2.17 & 2.38 \\
530M & 0.72 & 0.72 & 1.00 [0.86, 1.09] & 1.36 & 1.49 \\
750M$^{\dagger}$ & 0.74 & 0.75 & 0.98 [0.83, 1.07] & 0.95 & 1.04 \\
\bstrut 1B   & 0.53 & 0.66 & 0.80 [0.42, 0.96] & 1.54 & 1.69 \\
\bottomrule
\end{tabularx}
\endgroup
\caption{Per-scale DataDecide porting table underlying Figure~\ref{fig:proxy} ($350$ correlation cells; $3{,}497$ discrete accuracy magnitude cells). $^*$Capped at $1.00$ due to shared default-seed dependence (Section~\ref{app:t1-lambda}); $^{\dagger}$750M terminates at $41\%$ of nominal token budget.}
\label{tab:t1b}
\end{table*}

\subsection{Within-Task Noise Ranking Ceiling}
\label{app:t1-ranking}

Ranking the $25$ recipes by their noise within each $(\text{scale}, \text{task})$ cell (Figure~\ref{fig:t1-panels}a; Table~\ref{tab:t1-ranking}) yields a median Kendall's $\tau$ of $0.03$ across scales, whereas simulating an oracle proxy against a 3-seed $\chi^2_2$ draw ($B = 4{,}000$ replicates) reaches $\tau \approx 0.53$ across the 14 scales ($0.49$--$0.56$).

\begin{table*}[!t]
\centering
\small
\begin{minipage}[t]{0.484\textwidth}
\centering
\begingroup
\supptabsetup
\setlength{\tabcolsep}{3.0pt}
\begin{tabularx}{\linewidth}{l C{0.92} C{0.88} C{1.20}}
\toprule
\tstrut\bstrut\textbf{Scale} & \textbf{Obs.\ $\tau$ (task)} & \textbf{Ceiling $\tau$} & \textbf{Macro Obs.\ / Ceil.} \\
\midrule
\tstrut 4M   & $+0.03$ & 0.53 & $+0.07$ / 0.35 \\
6M   & $-0.05$ & 0.50 & $+0.12$ / 0.38 \\
8M   & $+0.09$ & 0.56 & $-0.18$ / 0.29 \\
10M  & $+0.02$ & 0.52 & $+0.33$ / 0.33 \\
14M  & $+0.09$ & 0.56 & $+0.07$ / 0.37 \\
16M  & $-0.04$ & 0.49 & $-0.04$ / 0.32 \\
20M  & $-0.00$ & 0.54 & $+0.21$ / 0.30 \\
\rowcolor{bluerow}\textbf{60M}  & $+0.07$ & 0.49 & $+0.23$ / 0.23 \\
90M  & $+0.06$ & 0.51 & $+0.31$ / 0.31 \\
\rowcolor{bluerow}\textbf{150M} & $-0.02$ & 0.56 & $+0.09$ / 0.23 \\
300M & $+0.00$ & 0.54 & $-0.07$ / 0.31 \\
530M & $+0.05$ & 0.56 & $+0.33$ / 0.33 \\
750M$^{\dagger}$ & $+0.15$ & 0.51 & $+0.15$ / 0.39 \\
\bstrut 1B   & $+0.00$ & 0.53 & $+0.39$ / 0.29 \\
\bottomrule
\end{tabularx}
\endgroup
\caption{Kendall's $\tau$ when ranking the 25 recipes by estimated noise within each task (median over 10 OLMES tasks) versus the 3-seed oracle-proxy ceiling.}
\label{tab:t1-ranking}
\end{minipage}\hfill
\begin{minipage}[t]{0.484\textwidth}
\centering
\begingroup
\supptabsetup
\setlength{\tabcolsep}{3.0pt}
\begin{tabularx}{\linewidth}{l C{0.92} C{0.88} C{1.20}}
\toprule
\tstrut\bstrut\textbf{Scale} & \textbf{LOO $R_{\log}$} & \textbf{LOO Ceil.} & \textbf{$\hat{\lambda}$ [95\% CI]} \\
\midrule
\tstrut 4M   & 0.54 & 0.67 & 0.79 [0.70, 0.86] \\
6M   & 0.32 & 0.65 & 0.49 [0.45, 0.70] \\
8M   & 0.51 & 0.61 & 0.83 [0.60, 0.92] \\
10M  & 0.50 & 0.66 & 0.76 [0.59, 0.88] \\
14M  & 0.58 & 0.65 & 0.89 [0.70, 1.00] \\
16M  & 0.52 & 0.61 & 0.86 [0.61, 0.95] \\
20M  & 0.58 & 0.61 & 0.95 [0.86, 1.06] \\
\rowcolor{bluerow}\textbf{60M}  & 0.55 & 0.57 & 0.96 [0.88, 1.17] \\
90M  & 0.55 & 0.53 & 1.03 [0.98, 1.16] \\
\rowcolor{bluerow}\textbf{150M} & 0.59 & 0.55 & 1.07 [0.83, 1.16] \\
300M & 0.47 & 0.54 & 0.88 [0.66, 1.08] \\
530M & 0.52 & 0.53 & 0.97 [0.72, 1.14] \\
750M$^{\dagger}$ & 0.55 & 0.58 & 0.96 [0.69, 1.10] \\
\bstrut 1B   & 0.31 & 0.47 & 0.66 [0.51, 0.94] \\
\bottomrule
\end{tabularx}
\endgroup
\caption{Leave-one-seed-out (LOO) cross-task correlation porting on DataDecide with zero shared runs between proxy and seed arms ($\nu_y = 1$; Section~\ref{app:t1-lambda}).}
\label{tab:lambda-loo}
\end{minipage}
\end{table*}

\subsection{Proof of Proposition~1, Corollary~1 Arithmetic, and Monte-Carlo Calibration}
\label{app:t1-proof}

We restate and prove Proposition~1 from Section~\ref{sec:proxy-ceiling}. Write the observed log-relative-spread estimators on task $t \in \{1, \dots, k\}$ as $U_t = \log S_{x,t} = a_t + \eta_{x,t}$ and $Z_t = \log S_{y,t} = b_t + \eta_{y,t}$, where $(a_t, b_t)$ have marginal variance $\sigma_a^2$ and correlation $\lambda = \operatorname{corr}(a_t, b_t)$, and under independent normal arms with $\nu_x = m - 1$ and $\nu_y = n - 1$ degrees of freedom, $\eta_{x,t} = \tfrac{1}{2}\log(\chi^2_{\nu_x}/\nu_x)$ and $\eta_{y,t} = \tfrac{1}{2}\log(\chi^2_{\nu_y}/\nu_y)$ are independent of $(a_t, b_t)$ and of each other.

\begin{proof}[Proof of Proposition~\ref{prop:t1-bound}]
For $W \sim \chi^2_\nu$, $\log(W/2)$ has cumulant generating function $\log \Gamma(\nu/2 + s) - \allowbreak \log \Gamma(\nu/2)$, whose second derivative at $s = 0$ is the trigamma function $\psi_1(\nu/2)$. Scaling by $1/2$ gives $\operatorname{Var}(\eta_{x,t}) = \allowbreak \psi_1(\nu_x/2)/4$ and $\operatorname{Var}(\eta_{y,t}) = \allowbreak \psi_1(\nu_y/2)/4$ exactly. By independence of $\eta_{x,t}$ and $\eta_{y,t}$ from $(a_t, b_t)$, $\operatorname{Cov}(U_t, Z_t) = \allowbreak \operatorname{Cov}(a_t, b_t) = \allowbreak \lambda \sigma_a^2$, while $\operatorname{Var}(U_t) = \allowbreak \sigma_a^2 + \psi_1(\nu_x/2)/4$ and $\operatorname{Var}(Z_t) = \allowbreak \sigma_a^2 + \psi_1(\nu_y/2)/4$. Dividing covariance by the geometric mean of the marginal variances yields $\rho = \operatorname{corr}(U_t, Z_t) = \lambda A$ with attenuation factor
\[
A = \Bigl[\Bigl(1 + \frac{\psi_1(\nu_x/2)}{4\sigma_a^2}\Bigr)\Bigl(1 + \frac{\psi_1(\nu_y/2)}{4\sigma_a^2}\Bigr)\Bigr]^{-1/2} < 1,
\]
recovering two-arm errors-in-variables attenuation~\cite{spearman1904}. Under Fisher's $z$-transform, $\operatorname{atanh}(\hat{\rho})$ converges in distribution to ${\mathcal{N}\bigl(\operatorname{atanh}(\lambda A), (k - 3)^{-1}\bigr)}$, which has monotone likelihood ratio in $\lambda$ for known $A > 0$. Consequently, for testing $H_0: \lambda \le R_0$ at level $\alpha$, the boundary $\lambda = R_0$ is least favorable, the one-sided $z$-test rejecting when $\sqrt{k - 3}\,[\operatorname{atanh}(\hat{\rho}) - \allowbreak \operatorname{atanh}(A R_0)] > \allowbreak z_{1-\alpha}$ is uniformly most powerful in the Gaussian limit experiment, and its power even against an ideal proxy ($\lambda = 1$) is $\Phi\bigl(\sqrt{k - 3}\,[\operatorname{atanh}(A) - \allowbreak \operatorname{atanh}(A R_0)] - \allowbreak z_{1-\alpha}\bigr)$. Setting this upper bound $\ge 1 - \beta$ and solving for $k$ yields $k \ge 3 + (z_{1-\alpha} + z_{1-\beta})^2 / \allowbreak [\operatorname{atanh}(A) - \operatorname{atanh}(A R_0)]^2$. Treating $A$ as known strictly favors the test, as estimating $\sigma_a^2$ from finite tasks adds nuisance variance.
\end{proof}

\paragraph{Corollary~1 operating-point arithmetic.}
On DataDecide ($k = 10$ OLMES tasks, $m \le 5$ checkpoints so $\nu_x \le 4$, $n = 3$ seeds so $\nu_y = 2$, and bias-corrected median cross-task log-dispersion $\hat{\sigma}_a = 0.74$), testing $\lambda \ge 0.9$ at $\alpha = 0.05$ yields asymptotic power $0.088$ at $\lambda = 1$ ($0.089$ at the rounded design point $\sigma_a = 0.75$). Reaching $80\%$ power across the per-scale dispersion estimates requires $k = 266$ to $1{,}516$ tasks (median $503$; $k = 146$ for $R_0 = 0.80$, $243$ for $R_0 = 0.85$, and $509$ for $R_0 = 0.90$ at $\hat{\sigma}_a = 0.74$). Holding $k = 10$ fixed instead, $m = 5$ cannot reach $80\%$ power for any panel with $\sigma_a \le 2.04$; raising the checkpoint window to $m = 30$ ($\nu_x = 29$) requires $n \ge 159$ seeds per arm at $\hat{\sigma}_a = 0.74$ ($n \ge 135$ at $\sigma_a = 0.75$ and $n \ge 27$ at $\sigma_a = 1.0$). Even the 1B Signal \& Noise home budget ($n = 10, m = 30, k = 9$--$10$) attains Fisher-$z$ power $0.31$--$0.70$ across $\sigma_a \in [0.75, 1.25]$.

\paragraph{Finite-sample Monte-Carlo calibration and autocorrelation.}
Simulating the exact non-Gaussian log-$\chi^2$ model of Proposition~1 ($400{,}000$ replicates at $k = 10, m = 5, n = 3, \sigma_a = 0.74, R_0 = 0.9, \alpha = 0.05$) gives empirical Type-I error $0.069$ at $\lambda = 0.9$ and empirical power $0.124$ at $\lambda = 1$; under equicorrelated task errors ($\rho_{\mathrm{task}} = 0.2, 0.5$), Type-I error drops to $0.046, 0.019$ and power falls to $0.083, 0.036$. Moreover, adjacent checkpoints exhibit positive lag-1 autocorrelation ($\rho \approx 0.39$ at 150M, $0.34$ at 90M, $0.22$ at 60M), reducing effective checkpoint degrees of freedom to $\nu_x \approx 1.2$--$1.7$ and lowering the attenuation ceiling from $0.66$ to $0.42$--$0.51$.

\subsection{Leave-One-Seed-Out Shared-Run Check}
\label{app:t1-lambda}

Because the default-seed trajectory in DataDecide contributes both $x$ and one of the three final scores in $y$, positive error sharing slightly inflates raw $R_{\log}$. Computing $x$ on seed $s$ and $y$ on the remaining two seeds ($\nu_y = 1$, averaged over $s \in \{1,2,3\}$; Table~\ref{tab:lambda-loo}) lowers median $\hat{\lambda}$ from $0.93$ to $0.89$, with small-scale intervals falling below $0.90$ at 4M, 6M, and 10M. For median $y/x$ ratios, we apply the exact median of $\tfrac{1}{2}\log(\chi^2_\nu / \nu)$, equal to $-0.183$ at $\nu = 2$ and $-0.088$ at $\nu = 4$, giving bias-correction factors $1.10$ at $m = 5$, $1.07$ at $m = 4$, and $1.00$ at $m = 3$.

\subsection{Continuous Log-Perplexity Drift and Linear Detrending}
\label{app:t1-ppl}

\begin{table*}[!t]
\centering
\small
\begingroup
\supptabsetup
\setlength{\tabcolsep}{2.4pt}
\begin{tabularx}{\textwidth}{l r A{1.82} C{0.72} C{0.84} C{0.74} C{0.96} C{0.92}}
\toprule
& & & \multicolumn{2}{c}{\tstrut\bstrut\textbf{Median Calibration Ratio $y/x$}} & \multicolumn{2}{c}{\textbf{Cells Inside $[0.5, 2]$ Band}} & \\
\cmidrule(lr){4-5} \cmidrule(lr){6-7}
\tstrut\bstrut\textbf{Scale} & \textbf{Cells $N$} & \textbf{Window $m \times$ Count} & \textbf{Raw} & \textbf{Detrended} & \textbf{Raw} & \textbf{Detrended} & \textbf{Parity Gate} \\
\midrule
\tstrut 4M   & 275 & $3 \times 275$ & 0.22 & 0.76 & 17.5\% & 46.9\% (129) & \failTag \\
6M   & 264 & $3 \times 242 \;/\; 4 \times 22$ & 0.29 & 1.33 & 23.5\% & 44.3\% (117) & \failTag \\
8M   & 275 & $3 \times 44 \;/\; 4 \times 143 \;/\; 5 \times 88$ & 0.19 & 0.79 & 18.2\% & 55.3\% (152) & \failTag \\
10M  & 275 & $3 \times 99 \;/\; 4 \times 88 \;/\; 5 \times 88$ & 0.19 & 0.98 & 18.2\% & 42.2\% (116) & \failTag \\
14M  & 275 & $3 \times 11 \;/\; 5 \times 264$ & 0.14 & 0.61 & 12.0\% & 48.7\% (134) & \failTag \\
16M  & 275 & $5 \times 275$ & 0.21 & 0.85 & 21.1\% & 52.0\% (143) & \failTag \\
20M  & 275 & $5 \times 275$ & 0.45 & 1.71 & 45.1\% & 49.5\% (136) & \failTag \\
60M  & 275 & $5 \times 275$ & 0.89 & 3.16 & 64.0\% & 23.6\% (65)  & \failTag \\
90M  & 275 & $5 \times 275$ & 0.41 & 1.36 & 37.8\% & 59.3\% (163) & \failTag \\
150M & 275 & $5 \times 275$ & 0.43 & 1.70 & 34.2\% & 46.9\% (129) & \failTag \\
300M & 275 & $5 \times 275$ & 0.70 & 2.52 & 45.1\% & 36.0\% (99)  & \failTag \\
530M & 275 & $5 \times 275$ & 0.26 & 1.95 & 22.5\% & 43.3\% (119) & \failTag \\
\rowcolor{bluerow}\textbf{750M$^{\dagger}$} & 275 & $5 \times 275$ & 0.25 & \textcolor{cnavy}{\textbf{1.21}} & 20.7\% & \textbf{60.4\%} (166) & \failTag \\
\rowcolor{bluerow}\bstrut\textbf{1B}   & 275 & $3 \times 275$ & 0.16 & \textcolor{cnavy}{\textbf{1.26}} & 14.2\% & \textbf{57.5\%} (158) & \failTag \\
\bottomrule
\end{tabularx}
\endgroup
\caption{Continuous Paloma log-perplexity calibration across all $3{,}839$ usable trajectory cells ($14$ scales $\times$ $11$ domains, with $24$ recipes having $\ge 4$ common checkpoints at 6M and all $25$ recipes elsewhere), accompanying Section~\ref{sec:proxy-bias} and Figure~\ref{fig:proxy}b. Detrended ratios use the exact textbook ordinary-least-squares residual standard deviation $x_{\mathrm{dt}} = \sqrt{\sum_{t=1}^{m} e_t^2 / (m - 2)}$ over the final $m = \max(3, \min(5, \lfloor n_{\mathrm{common}}/2 \rfloor))$ common steps. The joint parity gate requires both $\operatorname{median}(y/x_{\mathrm{dt}}) \in [0.90, 1.10]$ and $> 50\%$ of cells inside $[0.5, 2]$ ($0/14$ scales pass). $^{\dagger}$750M terminates at $41\%$ of budget.}
\label{tab:t1c}
\end{table*}

On continuous Paloma log-perplexity ($22{,}709$ per-seed, per-step rows yielding $3{,}839$ cells with at least four common three-seed checkpoints; Table~\ref{tab:t1c} and Figure~\ref{fig:t1-panels}c), raw checkpoint spread mixes seed jitter with ongoing late-stage loss descent across coarse checkpoint grids, giving per-scale median ratios $y/x$ from $0.14$ (14M) to $0.89$ (60M), an overestimation of $1.1\times$ to $7\times$. Fitting an intercept-plus-slope line to the default seed's log-perplexity against training step on the final $m$ common steps and evaluating the textbook residual standard deviation $x_{\mathrm{dt}} = \sqrt{\sum_{t=1}^m e_t^2 / (m - 2)}$ removes linear drift without restoring a transferable error bar: $0$ of $14$ scales meet our joint calibration gate requiring both $\operatorname{median}(y / x_{\mathrm{dt}}) \in [0.90, 1.10]$ and strictly over $50\%$ of cells inside $[0.5, 2]$. In particular, 10M has median $0.98$ yet leaves only $42.2\%$ ($116/275$) of cells inside $[0.5, 2]$, whereas 750M and 1B place $60.4\%$ ($166/275$) and $57.5\%$ ($158/275$) inside $[0.5, 2]$ while overshooting parity at median ratios $1.21$ and $1.26$ (underestimation of seed noise after detrending, rising to $3.16\times$ at 60M and $2.52\times$ at 300M).

\subsection{Independent 10-Seed PolyPythias Check}
\label{app:t1-pp}

Comparing single-run checkpoint spread over final checkpoints past $72\%$ of training against 10-seed terminal-score standard deviations across the $9$ available $(\text{scale}, \text{task})$ cells on PolyPythias (Figure~\ref{fig:atlas-pp}b) yields a median underestimate of $1.80\times$ (interquartile range $1.22\times$ to $2.55\times$, reaching $4.2\times$ to $5.2\times$ on saturated \texttt{blimp} cells at 70M and 160M), confirming discrete-accuracy underestimation beyond OLMo and DataDecide.

\section{Single-Source Non-Identifiability and 1B Equivalence Bounds}
\label{app:t2}

\subsection{Per-Task 1B Single-Source Equivalence Table}
\label{app:t2-table}

\begin{figure*}[!t]
\centering
\includegraphics[width=\textwidth]{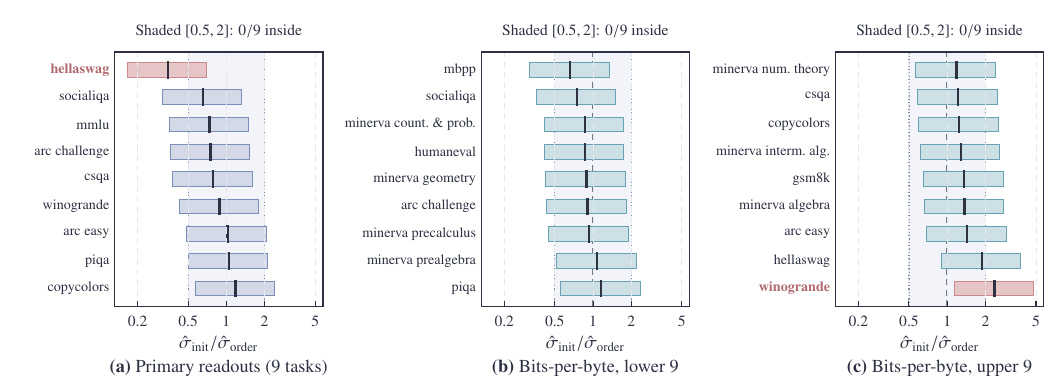}
\caption{Per-task analytic $95\%$ $F$ equivalence intervals for $\sigma_{\mathrm{init}} / \sigma_{\mathrm{order}}$ across all $27$ readouts on 1B Signal \& Noise (Table~\ref{tab:t2}), grouped into primary accuracy-like readouts (Panel a) and continuous bits-per-byte readouts sorted by ratio (Panels b--c). None of the $27$ intervals falls inside the shaded $[0.5, 2]$ equivalence band, while \texttt{hellaswag} (primary, $0.35$) and \texttt{winogrande} (bits-per-byte, $2.36$) exclude $1.0$ in opposite directions before multiplicity correction.}
\label{fig:t2-forest}
\end{figure*}

On 1B Signal \& Noise~\cite{signalandnoise2025}, we compute within-arm relative standard deviations $\hat{\sigma}_{\mathrm{init}}$ ($n = 10$, $\nu = 9$) and $\hat{\sigma}_{\mathrm{order}}$ ($n = 9$, $\nu = 8$) of terminal scores (mean of each run's final three checkpoints on the common step $\le 69{,}000$ grid) across $9$ primary accuracy-like tasks and $18$ continuous bits-per-byte tasks (Table~\ref{tab:t2} and Figures~\ref{fig:t2-forest}--\ref{fig:t2-plane}a). Testing containment inside the conventional $[0.5, 2]$ twofold equivalence band, $0$ of $27$ analytic $F(9, 8)$ confidence intervals fall inside $[0.5, 2]$ (Monte-Carlo coverage check across the observed coefficient-of-variation range $0.005$--$0.13$ confirms $0.946$--$0.951$ empirical coverage at nominal $0.95$), and only $2$ of $27$ percentile-bootstrap intervals ($2{,}000$ resamples) fall inside $[0.5, 2]$. Two tasks exclude $1.0$ in opposite directions before multiplicity correction (\texttt{hellaswag} primary at $0.35$ and \texttt{winogrande} bpb at $2.36$), and neither survives Bonferroni correction ($\alpha = 0.05/27$).

\begin{table*}[t]
\centering
\small
\begingroup
\supptabsetup
\renewcommand{\arraystretch}{0.97}
\setlength{\tabcolsep}{2.4pt}
\begin{tabularx}{\textwidth}{l C{0.80} C{0.80} C{0.64} C{1.10} C{1.38} C{1.28}}
\toprule
& \multicolumn{3}{c}{\tstrut\bstrut\textbf{Single-Source Relative SD}} & \multicolumn{3}{c}{\textbf{Equivalence Intervals on $\sigma_{\mathrm{init}} / \sigma_{\mathrm{order}}$}} \\
\cmidrule(lr){2-4} \cmidrule(l){5-7}
\tstrut\bstrut\textbf{Task} & \textbf{$\hat{\sigma}_{\mathrm{init}}$} & \textbf{$\hat{\sigma}_{\mathrm{order}}$} & \textbf{Ratio} & \textbf{95\% $F$ CI} & \textbf{95\% Boot.\ CI} & \textbf{Bonf.\ $F$ CI} \\
\midrule
\rowcolor{ourslight}\multicolumn{7}{l}{\tstrut\bstrut\textbf{\textcolor{cnavy}{Primary accuracy-like readouts}} \emph{($9$ tasks; median ratio $0.79$)}}\\
\midrule
\tstrut\texttt{hellaswag}     & 0.00428 & 0.0124  & \textcolor{crose}{\textbf{0.35}} & [0.17, 0.70] & [0.15, 1.26] & [0.10, 1.13] \\
\texttt{socialiqa}     & 0.0123  & 0.0188  & 0.65 & [0.31, 1.32] & [0.37, 1.19] & [0.19, 2.12] \\
\texttt{mmlu}          & 0.00401 & 0.00543 & 0.74 & [0.35, 1.50] & [0.43, 1.26] & [0.21, 2.40] \\
\texttt{arc\_challenge} & 0.0181  & 0.0241  & 0.75 & [0.36, 1.52] & [0.43, 1.75] & [0.22, 2.45] \\
\texttt{csqa}          & 0.0125  & 0.0159  & 0.79 & [0.38, 1.59] & [0.29, 1.75] & [0.23, 2.56] \\
\texttt{winogrande}    & 0.0129  & 0.0145  & 0.89 & [0.42, 1.79] & [0.51, 1.59] & [0.26, 2.88] \\
\texttt{arc\_easy}     & 0.00869 & 0.00852 & 1.02 & [0.49, 2.07] & [0.64, 4.42] & [0.29, 3.32] \\
\texttt{piqa}          & 0.00669 & 0.00641 & 1.04 & [0.50, 2.11] & [0.48, 3.03] & [0.30, 3.39] \\
\bstrut\texttt{copycolors}    & 0.127   & 0.107   & 1.18 & [0.57, 2.39] & [0.70, 2.24] & [0.34, 3.84] \\
\midrule
\rowcolor{ourslight}\multicolumn{7}{l}{\tstrut\bstrut\textbf{\textcolor{cnavy}{Continuous bits-per-byte readouts}} \emph{($18$ tasks; median ratio $1.17$)}}\\
\midrule
\tstrut\texttt{mbpp}                                     & 0.00879 & 0.0133  & 0.66 & [0.32, 1.33] & [0.33, 1.39] & [0.19, 2.14] \\
\texttt{socialiqa}                                & 0.00817 & 0.0110  & 0.74 & [0.36, 1.51] & [0.47, 1.26] & [0.21, 2.42] \\
\texttt{minerva\_math\_counting\_and\_probability} & 0.00504 & 0.00585 & 0.86 & [0.41, 1.74] & [0.43, 1.90] & [0.25, 2.80] \\
\texttt{humaneval}                                & 0.0296  & 0.0343  & 0.86 & [0.41, 1.75] & [0.40, 1.68] & [0.25, 2.81] \\
\texttt{minerva\_math\_geometry}                  & 0.00521 & 0.00586 & 0.89 & [0.43, 1.80] & [0.52, 1.96] & [0.26, 2.89] \\
\texttt{arc\_challenge}                           & 0.00621 & 0.00688 & 0.90 & [0.43, 1.83] & [0.47, 2.22] & [0.26, 2.93] \\
\texttt{minerva\_math\_precalculus}               & 0.00565 & 0.00607 & 0.93 & [0.45, 1.89] & [0.26, 2.67] & [0.27, 3.03] \\
\texttt{minerva\_math\_prealgebra}                & 0.00416 & 0.00387 & 1.08 & [0.52, 2.18] & [0.36, 1.97] & [0.31, 3.50] \\
\texttt{piqa}                                     & 0.00418 & 0.00362 & 1.16 & [0.55, 2.34] & [0.37, 2.52] & [0.33, 3.76] \\
\texttt{minerva\_math\_number\_theory}            & 0.00345 & 0.00292 & 1.18 & [0.57, 2.40] & [0.35, 2.43] & [0.34, 3.85] \\
\texttt{csqa}                                     & 0.0133  & 0.0109  & 1.22 & [0.58, 2.47] & [0.58, 3.97] & [0.35, 3.96] \\
\texttt{copycolors}                               & 0.0786  & 0.0632  & 1.24 & [0.60, 2.52] & [0.54, 2.35] & [0.36, 4.05] \\
\texttt{minerva\_math\_intermediate\_algebra}     & 0.00526 & 0.00410 & 1.28 & [0.61, 2.60] & [0.62, 4.26] & [0.37, 4.17] \\
\texttt{gsm8k}                                    & 0.0123  & 0.00904 & 1.36 & [0.65, 2.75] & [0.78, 3.01] & [0.39, 4.42] \\
\texttt{minerva\_math\_algebra}                   & 0.00484 & 0.00353 & 1.37 & [0.66, 2.78] & [0.62, 3.41] & [0.40, 4.46] \\
\texttt{arc\_easy}                                & 0.0152  & 0.0106  & 1.43 & [0.69, 2.91] & [0.67, 4.05] & [0.41, 4.67] \\
\texttt{hellaswag}                                & 0.00399 & 0.00213 & 1.88 & [0.90, 3.80] & [1.02, 3.25] & [0.54, 6.10] \\
\bstrut\texttt{winogrande}                               & 0.0232  & 0.00982 & \textcolor{crose}{\textbf{2.36}} & [1.13, 4.79] & [1.49, 4.52] & [0.68, 7.69] \\
\bottomrule
\end{tabularx}
\endgroup
\caption{Per-task single-source relative-SD ratios $\hat{\sigma}_{\mathrm{init}} / \hat{\sigma}_{\mathrm{order}}$ and $95\%$ confidence intervals on 1B Signal \& Noise ($0/27$ analytic $F$ intervals and $2/27$ bootstrap intervals fall inside $[0.5, 2]$), accompanying Section~\ref{sec:sources-nonid} and Figure~\ref{fig:main3} (middle).}
\label{tab:t2}
\end{table*}

\subsection{Sample-Size Requirements for Marginal Parity}
\label{app:t2-power}

\begin{figure*}[t]
\centering
\includegraphics[width=\textwidth]{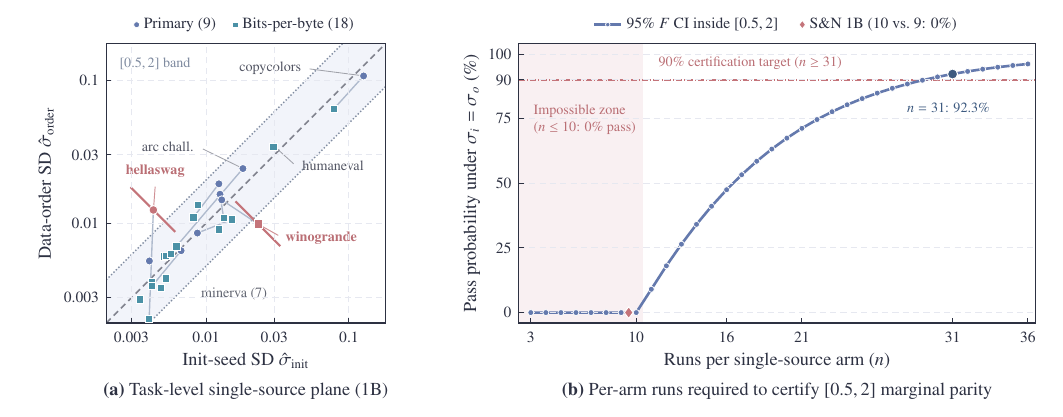}
\caption{Single-source geometry and per-arm sample-size requirements for marginal parity certification. \textbf{Panel a:} log--log plane of $\hat{\sigma}_{\mathrm{init}}$ versus $\hat{\sigma}_{\mathrm{order}}$ on 1B Signal \& Noise across primary (circles) and bits-per-byte (squares) readouts, with gray connectors linking the eight shared tasks and anti-diagonal $F$-interval segments marking \texttt{hellaswag} and \texttt{winogrande}. \textbf{Panel b:} analytic probability that a $95\%$ $F$ confidence interval falls inside $[0.5, 2]$ under true parity $\sigma_i = \sigma_o$ as a function of per-arm runs $n$ (Table~\ref{tab:t2power}); budgets $n \le 10$ have $0\%$ pass probability, and reaching $90\%$ requires $n \ge 31$ runs per arm.}
\label{fig:t2-plane}
\end{figure*}

Even to certify marginal parity $\sigma_i = \sigma_o$ within a factor-of-two band $[0.5, 2]$ on standard deviations (a $4\times$ band $[0.25, 4]$ on variance ratios), the $95\%$ $F$-interval half-width $F_{0.975}(\nu, \nu)$ exceeds $4.0$ for every arm budget $n \le 10$, including the $10$-vs-$9$ Signal \& Noise release (half-width $4.23\times$, pass probability $0\%$; Table~\ref{tab:t2power} and Figure~\ref{fig:t2-plane}b). Reaching $> 90\%$ pass probability under true parity $\sigma_i / \sigma_o = 1$ requires $n \ge 31$ runs per arm. Crucially, Remark~\ref{rem:t2-nonid} shows that even exact marginal parity $\sigma_i = \sigma_o$ leaves total variance $\sigma_{\mathrm{all}}^2$ unidentified.

\begin{table*}[!t]
\centering
\small
\begin{minipage}[t]{0.484\textwidth}
\centering
\begingroup
\supptabsetup
\setlength{\tabcolsep}{3.0pt}
\begin{tabularx}{\linewidth}{c C{0.96} C{1.18} C{0.86}}
\toprule
\tstrut\bstrut\textbf{$n$ / arm} & \textbf{$F$ Half-Width} & \textbf{$\hat{r}$ Pass Window} & \textbf{Pass Prob.} \\
\midrule
\tstrut 3  & $39.0\times$ & \nval & \zpct \\
6  & $7.15\times$ & \nval & \zpct \\
8  & $4.99\times$ & \nval & \zpct \\
10 & $4.03\times$ & \nval & \zpct \\
\rowcolor{bluerow}\textbf{10 vs.\ 9} & \textcolor{crose}{\textbf{$4.23\times$}} & \nval & \textcolor{crose}{\textbf{0.0\%}} \\
11 & $3.72\times$ & $[0.964, 1.037]$ & 9.0\% \\
16 & $2.86\times$ & $[0.846, 1.182]$ & 47.5\% \\
21 & $2.46\times$ & $[0.785, 1.274]$ & 71.3\% \\
\rowcolor{ourslight}\bstrut\textbf{31} & \textcolor{cnavy}{\textbf{$2.07\times$}} & $[0.720, 1.389]$ & \textcolor{cnavy}{\textbf{92.3\%}} \\
\bottomrule
\end{tabularx}
\endgroup
\caption{Sample-size requirements per single-source arm for an analytic $95\%$ $F$ confidence interval inside $[0.5, 2]$ under true parity $\sigma_i = \sigma_o$.}
\label{tab:t2power}
\end{minipage}\hfill
\begin{minipage}[t]{0.484\textwidth}
\centering
\begingroup
\supptabsetup
\setlength{\tabcolsep}{3.0pt}
\begin{tabularx}{\linewidth}{l C{0.76} C{1.24}}
\toprule
\tstrut\bstrut\textbf{Quantity} & \textbf{Median} & \textbf{Spread / Note} \\
\midrule
\rowcolor{ourslight}\multicolumn{3}{l}{\tstrut\bstrut\textbf{\textcolor{cnavy}{Additive sensitivity $\sqrt{\sigma_i^2 + \sigma_o^2}/\sigma_i$}} \emph{(S\&N 1B)}}\\
\midrule
\tstrut Primary tasks ($k{=}9$) & \textbf{$1.62\times$} & IQR $1.40$--$1.68$ \\[3pt]
\bstrut Bits-per-byte ($k{=}18$) & \textbf{$1.32\times$} & IQR $1.25$--$1.50$ \\
\midrule
\rowcolor{ourslight}\multicolumn{3}{l}{\tstrut\bstrut\textbf{\textcolor{cnavy}{DataDecide-1B bundled $\hat{\sigma}$ / S\&N $\hat{\sigma}_{\mathrm{init}}$}} \emph{($k{=}8$)}}\\
\midrule
\tstrut Raw ratio & $1.06\times$ & IQR $0.92$--$1.19$ \\[3pt]
\bstrut $c_4$-corrected & $1.19\times$ & $\nu = 2$ (CI ${\sim}6\times$) \\
\bottomrule
\end{tabularx}
\endgroup
\caption{Additive-model sensitivity factor on 1B Signal \& Noise versus empirical cross-suite bundled comparison on 1B DataDecide (Section~\ref{app:t2-proof}).}
\label{tab:t2bundle}
\end{minipage}
\end{table*}

\subsection{Proof of Remark~1 and Additive Sensitivity Check}
\label{app:t2-proof}

\begin{proof}[Proof of Remark~\ref{rem:t2-nonid}]
Under the reference-cell decomposition $Y_r(i, d, \varepsilon) = \allowbreak \mu_r + a_r(i) + b_r(d) + c_r(i, d) + \varepsilon$ with $c_r(i, d_0) \equiv 0$ and $c_r(i_0, d) \equiv 0$, single-source arms at fixed $d_0$ and fixed $i_0$ identify the marginal laws of $a_r(I)$ (variance $\sigma_i^2 > 0$) and $b_r(D)$ (variance $\sigma_o^2 > 0$). Under independent atomless random sources $I \perp D$, the coordinate union $(\mathcal{I} \times \{d_0\}) \cup (\{i_0\} \times \mathcal{D})$ has product measure zero under $P_I \otimes P_D$, leaving $c_r(i, d)$ unrestricted almost everywhere off the coordinate slices. Even in the noiseless limit $\varepsilon \equiv 0$, setting $c_r(i, d) \equiv 0$ gives $\sigma_{\mathrm{all}}^2 = \allowbreak \operatorname{Var}(a_r(I) + b_r(D)) = \allowbreak \sigma_i^2 + \sigma_o^2$, whereas setting $c_r(i, d) = \allowbreak -b_r(d)$ off the reference slices yields $Y_r(I, D) = \allowbreak \mu_r + a_r(I)$ almost surely and thus $\sigma_{\mathrm{all}}^2 = \sigma_i^2$. Similarly, on the discrete uniform $2 \times 2$ grid $\{0, 1\}^2$ with $T(0, 0) = 0$ and $T(1, 0) = T(0, 1) = 1$, both coordinate slices follow the fair Bernoulli$(1/2)$ law with $\sigma_i^2 = \sigma_o^2 = 1/4$, while varying the unseen corner $T(1, 1) = c \in \{0, 2, 4\}$ gives $\operatorname{Var}(T) = \allowbreak (2 + c^2)/4 - ((2 + c)/4)^2 \in \{1/4, 1/2, 9/4\}$, shifting $\sigma_{\mathrm{all}}^2 / \sigma_i^2$ across $\{1, 2, 9\}$ under identical single-source marginals. Finally, expanding $\operatorname{Var}(a_r(I) + b_r(D) + c_r(I, D))$ under $I \perp D$ gives
\begin{align*}
\sigma_{\mathrm{all}}^2 &= \sigma_i^2 + \sigma_o^2 + \operatorname{Var}(c_r) \\
&\quad + 2\operatorname{Cov}(a_r, c_r) + 2\operatorname{Cov}(b_r, c_r);
\end{align*}
whenever $\operatorname{Cov}(a_r, c_r) + \operatorname{Cov}(b_r, c_r) \ge 0$, non-negativity $\operatorname{Var}(c_r) \ge 0$ implies $\sigma_{\mathrm{all}} / \sigma_i \ge \sqrt{1 + \sigma_o^2/\sigma_i^2}$, an off-slice covariance condition untestable from single-source arms.
\end{proof}

Under the alternative sum-to-zero ANOVA parametrization, each single-source slice at $d_0$ or $i_0$ absorbs its fixed-slice interaction $a_r(I) + c_r(I, d_0)$, and non-identifiability of off-slice variation holds identically. Table~\ref{tab:t2bundle} contrasts the additive-independence sensitivity factor $\sqrt{\hat{\sigma}_i^2 + \hat{\sigma}_o^2}/\hat{\sigma}_i$ on 1B Signal \& Noise (median $1.62\times$ primary, $1.32\times$ bpb) against the empirical ratio of 1B DataDecide bundled spread to Signal \& Noise initialization spread across $8$ shared benchmarks ($1.06\times$ raw, $1.19\times$ after $c_4$ small-sample correction).

\section{Controlled 54-Run 20M Crossed Grid and PolyPythias 160M Decoupled Arms}
\label{app:crossed}

\subsection{PolyPythias 160M Decoupled Evaluation}
\label{app:pp160}

PolyPythias~\cite{polypythias2025} releases model weights without benchmark scores for three initialization-only and three data-order-only 160M runs alongside its ten bundled 160M seeds. Evaluating all $16$ checkpoints uniformly across six benchmarks (\texttt{lm-\allowbreak evaluation-\allowbreak harness} v0.4.12; Table~\ref{tab:pp160-decomp}) shows that with three runs per decoupled arm ($\nu = 2$) and one run per cell, interaction contrasts $\hat{\sigma}^2_{\mathrm{int}} = \allowbreak \hat{\sigma}^2_{\mathrm{bundled}} - \hat{\sigma}^2_{\mathrm{init}} - \hat{\sigma}^2_{\mathrm{order}}$ carry $-V_\varepsilon$ bias and have $95\%$ bootstrap intervals spanning zero on all $6/6$ tasks, while marginal ratios $\hat{\sigma}_{\mathrm{init}} / \hat{\sigma}_{\mathrm{order}}$ drift from $0.49$ to $2.67$ across the five non-degenerate tasks ($0.08$ on \texttt{social\_\allowbreak iqa}).

\subsection{\texorpdfstring{54-Run 20M $4 \times 4 \times 3$ Crossed Control and Bundled Parity}{54-Run 20M 4x4x3 Crossed Control and Bundled Parity}}
\label{app:crossed20m}

To separate source interaction $c_r(i, d)$ from run-level hardware nondeterminism $\varepsilon$, we train a $4 \times 4 \times 3$ initialization-by-order crossed grid ($48$ runs: $4$ initialization seeds $\times$ $4$ data-order seeds $\times$ $3$ identical-seed hardware reruns per cell) plus $6$ additional bundled runs ($10$ bundled runs in total when pooling the $4$ grid-diagonal cells $(i_u, d_u)$) at 20M parameters ($1.91$B tokens, ${\approx}5\times$ Chinchilla) under DataDecide's published 20M OLMo architecture and optimizer schedule, splitting initialization and data-order RNG streams explicitly.

\begin{table*}[t]
\centering
\small
\begingroup
\supptabsetup
\setlength{\tabcolsep}{3.0pt}
\begin{tabularx}{\textwidth}{l C{0.78} C{0.80} >{\columncolor{csofttealbg}}C{1.06} C{1.40} C{0.96}}
\toprule
& \multicolumn{3}{c}{\tstrut\bstrut\textbf{Single-Source \& Bundled Spread (pp)}} & \multicolumn{2}{c}{\textbf{Interaction Contrast \& Additive Factor}} \\
\cmidrule(lr){2-4} \cmidrule(l){5-6}
\tstrut\bstrut\textbf{Task} & \textbf{$\hat{\sigma}_{\mathrm{init}}$ ($n{=}3$)} & \textbf{$\hat{\sigma}_{\mathrm{order}}$ ($n{=}3$)} & \textbf{\textcolor{csoftteal}{$\hat{\sigma}_{\mathrm{bundled}}$ ($n{=}10$)}} & \textbf{$\hat{\sigma}^2_{\mathrm{int}}$ [95\% Bootstrap CI]} & \textbf{$\sqrt{\hat{\sigma}_i^2+\hat{\sigma}_o^2}/\hat{\sigma}_i$} \\
\midrule
\tstrut\icoDot\ \texttt{blimp}          & 0.88 & 0.33 & \textcolor{csoftteal}{\textbf{1.33}} & $+0.89$ [$-0.20$, $+2.30$] & $1.07\times$ \\
\icoDot\ \texttt{arc\_easy}      & 0.81 & 1.67 & \textcolor{csoftteal}{\textbf{0.59}} & $-3.10$ [$-4.10$, $+0.20$] & $2.28\times$ \\
\icoDot\ \texttt{arc\_challenge} & 0.69 & 0.45 & \textcolor{csoftteal}{\textbf{0.55}} & $-0.38$ [$-0.60$, $+0.40$] & $1.19\times$ \\
\icoDot\ \texttt{piqa}           & 0.49 & 0.57 & \textcolor{csoftteal}{\textbf{0.45}} & $-0.36$ [$-0.60$, $+0.20$] & $1.52\times$ \\
\icoDot\ \texttt{social\_iqa}    & 0.06 & 0.76 & \textcolor{csoftteal}{\textbf{0.46}} & $-0.37$ [$-0.60$, $+0.30$] & \textcolor{crose}{\textbf{$12.97\times$}} \\
\bstrut\icoDot\ \texttt{lambada\_openai} & 1.27 & 1.91 & \textcolor{csoftteal}{\textbf{1.37}} & $-3.38$ [$-5.10$, $+2.20$] & $1.80\times$ \\
\bottomrule
\end{tabularx}
\endgroup
\caption{Decoupled variance decomposition on 160M PolyPythias across 16 evaluated checkpoints. Standard deviations are expressed in accuracy percentage points ($\times 100$) and $\hat{\sigma}^2_{\mathrm{int}}$ in squared percentage points ($\text{pp}^2$), accompanying Section~\ref{sec:sources-nonid}.}
\label{tab:pp160-decomp}
\end{table*}

\paragraph{Variance components and $F$-inversion.}
For a balanced $A \times B \times K$ two-way random-effects design ($A = B = 4, K = 3$), let $\mathrm{MS}_A$ ($\nu_A = 3$), $\mathrm{MS}_B$ ($\nu_B = 3$), $\mathrm{MS}_{AB}$ ($\nu_{AB} = 9$), and $\mathrm{MS}_E$ ($\nu_E = 32$) denote the row, column, interaction, and within-cell error mean squares. Unbiased method-of-moments variance estimators (truncated at zero for standard-deviation reporting in Table~\ref{tab:crossed20m}) are $\hat{\sigma}_\varepsilon^2 = \mathrm{MS}_E$, $\hat{\sigma}_c^2 = \allowbreak \max\bigl((\mathrm{MS}_{AB} - \mathrm{MS}_E)/K,\, 0\bigr)$, $\hat{\sigma}_i^2 = \allowbreak \max\bigl((\mathrm{MS}_A - \mathrm{MS}_{AB})/(BK),\, 0\bigr)$, and $\hat{\sigma}_o^2 = \allowbreak \max\bigl((\mathrm{MS}_B - \mathrm{MS}_{AB})/(AK),\, 0\bigr)$, with total crossed variance $\hat{\sigma}_{\mathrm{all}}^2 = \allowbreak \hat{\sigma}_i^2 + \hat{\sigma}_o^2 + \hat{\sigma}_c^2 + \hat{\sigma}_\varepsilon^2$. Under normal random effects, $(\mathrm{MS}_{AB}/\mathrm{MS}_E) / (1 + K\sigma_c^2/\sigma_\varepsilon^2) \sim F_{9, 32}$, so exact $95\%$ $F$-inversion bounds for $\theta = \sigma_c^2/\sigma_\varepsilon^2$ map monotonically to the interaction share $\rho = \sigma_c^2 / (\sigma_c^2 + \sigma_\varepsilon^2) = \theta / (1 + \theta)$, yielding $0.00$ lower bounds on all six tasks and upper bounds of $0.31$ to $0.54$ on the five unquantized benchmarks ($0.70^{\dagger}$ on \texttt{lambada\_\allowbreak openai}, where 20M exact-match accuracy sits near its quantized floor with $\hat{\sigma}_\varepsilon = 0.03$~pp and $\hat{\sigma}_c = 0.02$~pp). Across the twelve row/column main-effect $F_{3, 9}$ tests, the smallest uncorrected $p$-value is $0.052$ (\texttt{blimp} data order), and none survives multiplicity correction; testing for rerun-batch fixed effects alters no variance-component verdict.

\paragraph{Conditional single-source slices and 10-seed proxy under-reading.}
Fixing one data-order level on our 20M grid and varying initialization alone produces conditional-slice standard deviations spanning $0.66\times$ to $1.59\times$ the bundled standard deviation across tasks (mean ${\approx}1.0\times$), with individual slices on the same task swinging by up to $8\times$ because each slice conflates $a_r(I) + c_r(I, d_0) + \varepsilon$. Evaluating the last-five-checkpoint proxy across the ten bundled 20M runs on the two checkpoint-dense benchmarks shows a median underestimate of $4.0\times$ ($95\%$ bootstrap CI $[2.2, 5.6]$) on \texttt{blimp} and $2.4\times$ ($[0.9, 3.8]$) on \texttt{lambada\_\allowbreak openai}, alongside $5.1\times$ on 160M PolyPythias \texttt{blimp} (Table~\ref{tab:crossed-summary}).

\begin{table*}[!t]
\centering
\small
\begingroup
\supptabsetup
\begin{tabularx}{\textwidth}{A{0.82} A{0.96} A{1.28} A{0.94}}
\toprule
\tstrut\bstrut\textbf{Decomposition Point} & \textbf{Marginal Summary} & \textbf{Interaction vs.\ Hardware Noise} & \textbf{Checkpoint-Proxy Check} \\
\midrule
\tstrut\icoDot\ \textbf{Signal \& Noise $\cdot$ 1B} & $\sqrt{\hat{\sigma}_i^2 + \hat{\sigma}_o^2}/\hat{\sigma}_i$ median $1.62\times$ (primary), $1.32\times$ (bpb) & Unidentifiable (single-source arms only; $0/27$ $F$ CIs inside $[0.5, 2]$) & Home $R^2 = 0.82/0.84$, median $y/x = 0.98$; uncertifiable at $n{=}3$ \\[2pt]
\bstrut\icoDot\ \textbf{PolyPythias $\cdot$ 160M} & $\sqrt{\hat{\sigma}_i^2 + \hat{\sigma}_o^2}/\hat{\sigma}_i$ median $1.66\times$ ($1.52\times$ excl.\ \texttt{social\_iqa}) & Unresolved at $n{=}3$ ($95\%$ bootstrap CIs span $0$ on $6/6$ tasks; confounded with $\varepsilon$) & $y/x = 5.1\times$ underestimate on dense \texttt{blimp} runs \\
\midrule
\rowcolor{oursbg}\tstrut\bstrut\icoDot\ \textbf{Crossed Grid $\cdot$ 20M (Ours)} & Main effects $\hat{\sigma}_i, \hat{\sigma}_o \approx 0$ (all $F_{3,9}$ $p \ge 0.052$) & Replicated $4 \times 4 \times 3$: interaction share $\hat{\rho}$ median $0.05$ ($0.00$--$0.29$); hardware $\hat{\sigma}_\varepsilon$ dominates; $\hat{\sigma}_{\mathrm{bun}} \approx \hat{\sigma}_{\mathrm{all}}$ & $y/x = 2.4\times$ (\texttt{lambada}) to $4.0\times$ (\texttt{blimp}) at $n{=}10$ \\
\bottomrule
\end{tabularx}
\endgroup
\caption{Synthesis of the three multi-source observations across 1B, 160M, and 20M accompanying Sections~\ref{sec:sources-nonid}--\ref{sec:sources-crossed}.}
\label{tab:crossed-summary}
\end{table*}

\paragraph{Declared 20M training and evaluation details.}
Because DCLM-Baseline raw shards were unavailable on our local cluster mirror, our 20M runs trained on the high-quality Common Crawl subset of the public Dolmino mix using a minimal verified reproduction of DataDecide's 20M OLMo model configuration and learning-rate/batch schedule, scored with a deterministic batched log-likelihood evaluator replicating the OLMES/harness YAML scoring rules verbatim.

\section{\texorpdfstring{Cross-Recipe Variance Heteroscedasticity: Full 3,850-Cell $\sigma$ Atlas}{Cross-Recipe Variance Heteroscedasticity: Full 3,850-Cell Sigma Atlas}}
\label{app:atlas}

\begin{figure*}[!t]
\centering
\includegraphics[width=\textwidth]{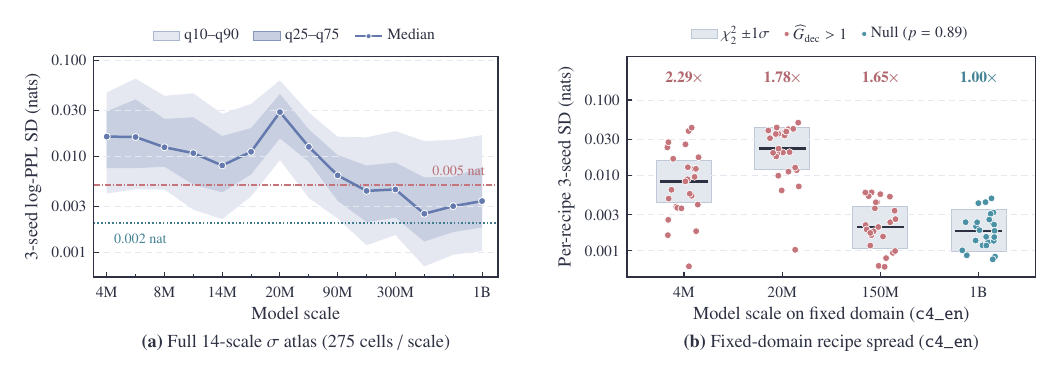}
\caption{Cross-recipe log-perplexity variance dispersion across DataDecide's $3{,}850$ Paloma cells. \textbf{Panel a:} 14-scale three-seed log-perplexity standard-deviation quantiles ($275$ cells per scale, Table~\ref{tab:sigma}) against $0.005$-nat and $0.002$-nat tail thresholds. \textbf{Panel b:} per-recipe three-seed standard deviations across all $25$ mixtures on fixed domain \texttt{c4\_en} against the $\chi^2_2$ homogeneous-sampling $\pm 1\sigma$ band, showing deconvolved spreads $\widehat{G}_{\mathrm{dec}}$ of $2.29\times, 1.78\times,$ and $1.65\times$ at 4M, 20M, and 150M versus $1.00\times$ ($p = 0.89$) on the 1B negative control.}
\label{fig:atlas-spread}
\end{figure*}

Across DataDecide's $14$ scales $\times$ $25$ mixtures $\times$ $11$ Paloma domains, we compute the three-seed terminal log-perplexity standard deviation $\hat{\sigma}_r$ (in nats) at each recipe's common final step, yielding $275$ cells per scale and $3{,}850$ cells overall (Table~\ref{tab:sigma} and Figure~\ref{fig:atlas-spread}a; Section~\ref{sec:sources-hetero}, Figure~\ref{fig:hetero}). Dividing rank-adjacent recipe mean gaps by the per-scale median $\hat{\sigma}_r$ gives median normalized gaps of $1.22, 1.33, 1.37, 1.54, 1.88, 1.41,$ and $0.50$ across 4M, 6M, 8M, 10M, 14M, 16M, and 20M ($1.02$ to $4.17$ across 60M--1B), with the lower quartile below $1.0\sigma$ at every scale through 90M.

\begin{table*}[!t]
\centering
\small
\begingroup
\supptabsetup
\setlength{\tabcolsep}{2.8pt}
\begin{tabularx}{\textwidth}{l C{0.68} C{0.94} C{0.94} C{0.98} C{0.94} C{0.94} C{1.06} C{1.26} C{1.26}}
\toprule
& & \multicolumn{5}{c}{\tstrut\bstrut\textbf{Three-Seed Log-Perplexity SD Quantiles (nats)}} & \multicolumn{3}{c}{\textbf{Dispersion \& Tail Share}} \\
\cmidrule(lr){3-7} \cmidrule(l){8-10}
\tstrut\bstrut\textbf{Scale} & \textbf{Grid$^{\dagger}$} & \textbf{q10} & \textbf{q25} & \textbf{Median} & \textbf{q75} & \textbf{q90} & \textbf{q90 / q10} & \textbf{$> 0.005$ nat} & \textbf{$> 0.002$ nat} \\
\midrule
\tstrut 4M   & 5  & 0.0041 & 0.0075 & 0.0160 & 0.0294 & 0.0462 & $11.3\times$ & 84\% & 97\% \\
6M   & 6  & 0.0045 & 0.0071 & 0.0160 & 0.0389 & 0.0646 & $14.4\times$ & 87\% & 99\% \\
8M   & 9  & 0.0045 & 0.0078 & 0.0124 & 0.0245 & 0.0426 & $9.5\times$  & 87\% & 98\% \\
10M  & 8  & 0.0028 & 0.0051 & 0.0108 & 0.0254 & 0.0452 & $16.1\times$ & 75\% & 95\% \\
14M  & 15 & 0.0022 & 0.0042 & 0.0080 & 0.0162 & 0.0276 & $12.5\times$ & 68\% & 93\% \\
16M  & 16 & 0.0038 & 0.0065 & 0.0111 & 0.0196 & 0.0351 & $9.2\times$  & 82\% & 97\% \\
\rowcolor{bluerow}\textbf{20M}  & 12 & 0.0091 & 0.0154 & \textbf{0.0288} & 0.0445 & 0.0615 & $6.8\times$  & 95\% & 99\% \\
60M  & 24 & 0.0037 & 0.0087 & 0.0125 & 0.0190 & 0.0285 & $7.7\times$  & 85\% & 97\% \\
90M  & 23 & 0.0022 & 0.0034 & 0.0063 & 0.0103 & 0.0160 & $7.3\times$  & 60\% & 92\% \\
\rowcolor{bluerow}\textbf{150M} & 30 & 0.0012 & 0.0021 & \textbf{0.0043} & 0.0080 & 0.0157 & $13.1\times$ & 44\% & 76\% \\
300M & 35 & 0.0015 & 0.0023 & 0.0045 & 0.0086 & 0.0183 & $12.2\times$ & 48\% & 80\% \\
530M & 40 & 0.0007 & 0.0013 & 0.0025 & 0.0060 & 0.0144 & \textcolor{crose}{\textbf{$20.6\times$}} & 29\% & 64\% \\
750M$^{\dagger}$ & 22 & 0.0009 & 0.0016 & 0.0030 & 0.0061 & 0.0148 & $16.4\times$ & 33\% & 67\% \\
\rowcolor{bluerow}\bstrut\textbf{1B}   & 6  & 0.0015 & 0.0023 & \textbf{0.0038} & 0.0081 & 0.0193 & $12.9\times$ & 41\% & 80\% \\
\bottomrule
\end{tabularx}
\endgroup
\caption{Full 14-scale $\sigma$ atlas across all $3{,}850$ DataDecide Paloma cells ($25$ recipes $\times$ $11$ domains per scale, in nats), underlying Figure~\ref{fig:hetero}a. $^{\dagger}$Grid lists median common evaluation checkpoints per cell; 750M ends at $41\%$ of nominal token budget.}
\label{tab:sigma}
\end{table*}

\paragraph{Deconvolved heterogeneity and domain tests.}
Within a fixed scale and domain, homogeneous three-seed Gaussian sampling implies $\operatorname{Var}(\log \hat{\sigma}_r) = \allowbreak \psi_1(1)/4 = \allowbreak \pi^2/24 \approx 0.411$. We estimate deconvolved cross-recipe geometric spread via
\[
\widehat{G}_{\mathrm{dec}} = \exp\Bigl(\sqrt{\max\bigl(\widehat{\operatorname{Var}}(\log \hat{\sigma}_r) - 0.411,\; 0\bigr)}\Bigr).
\]
Across all $11$ Paloma domains, median deconvolved spreads at 4M, 20M, and 150M are $1.54\times$ (range $[1.00,\allowbreak 2.29]$), $1.48\times$ ($[1.00,\allowbreak 2.26]$), and $1.87\times$ ($[1.00,\allowbreak 3.82]$). On C4-en (Figure~\ref{fig:atlas-spread}b), 4M spans from $0.0006$~nats (FineWeb-Edu) to $0.0429$~nats (Dolma1.7 without Reddit), giving a $2.29\times$ deconvolved spread ($95\%$ recipe bootstrap CI $[1.47, 3.06]$, Monte-Carlo $\chi^2_2$ homogeneity test $p = 0.005$; $p = 0.026$ under heavy-tailed $t_3$ innovations), whereas 1B C4-en provides a negative control with $\widehat{\operatorname{Var}}(\log \hat{\sigma}_r) = 0.231 < 0.411$ (deconvolved spread $1.00\times$, $p = 0.89$). Across all $11$ domains (Figure~\ref{fig:hetero}b), exact $\chi^2_2$ homogeneity tests at $p < 0.05$ (expecting $11 \times 0.05 = 0.55$ rejections under a shared floor) reject homogeneity in 3, 6, 1, 7, 5, 1, 4, 3, 2, 6, 3, 7, 5, and 3 domains across the 14 scales from 4M through 1B, including $3$ to $7$ domains at every scale from 150M to 1B.

\begin{figure*}[!t]
\centering
\includegraphics[width=\textwidth]{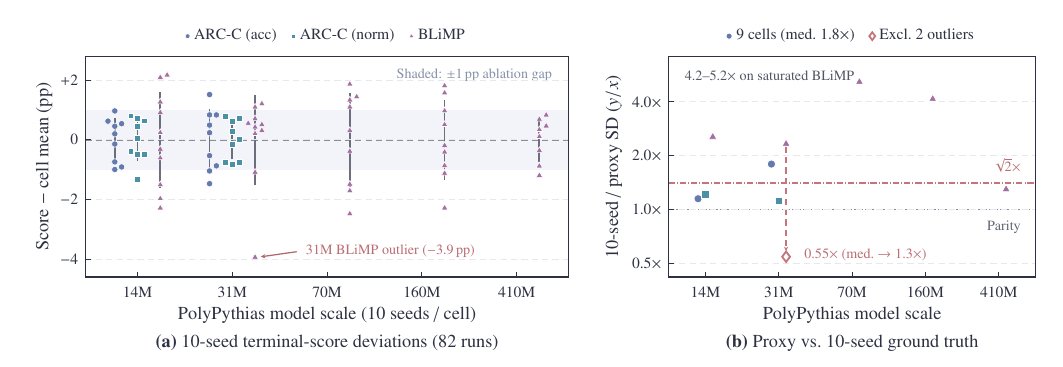}
\caption{Ten-seed ground-truth dispersion and checkpoint-proxy under-reading on PolyPythias. \textbf{Panel a:} per-seed terminal-score deviations from the cell mean across $82$ runs ($5$ scales, $10$ seeds per cell) with $\pm 1\sigma$ vertical bars against a typical $\pm 1\,$pp small-scale ablation gap. \textbf{Panel b:} ratio $y/x$ of 10-seed terminal standard deviation to single-run checkpoint spread across all $9$ cells (median $1.80\times$; shifting to $1.3\times$ when excluding two divergent 31M \texttt{blimp} seeds that lower that cell's ratio to $0.55\times$).}
\label{fig:atlas-pp}
\end{figure*}

\paragraph{Grid-density sensitivity at 20M and PolyPythias outliers.}
In Table~\ref{tab:sigma}, the 20M median ($0.0288$~nats) exceeds 16M ($0.0111$) and 60M ($0.0125$), coinciding with a sparser perplexity checkpoint grid ($12$ common checkpoints vs.\ $16$ and $24$). Averaging each seed's final two common checkpoints changes no scale's median by more than $11\%$ (20M shifts from $0.0288$ to $0.0295$~nats), leaving all cross-scale conclusions intact. On 10-seed PolyPythias (Figure~\ref{fig:atlas-pp}), 31M \texttt{blimp} contains two unstable training seeds (robust $z = -11.9$ and $-4.2$), lowering that cell's relative SD from $0.0216$ (10 seeds) to $0.0051$ (8 seeds) and shifting the 9-cell median ratio from $1.8\times$ to $1.3\times$.

\section{Proxy Recipe Rankings, Continuous Readouts, and Cross-Stack Validation}
\label{app:t3}

\subsection{\texorpdfstring{All-Scale Pairwise Replay and Realized Top-$k$ Regret}{All-Scale Pairwise Replay and Realized Top-k Regret}}
\label{app:t3-replay}

\begin{figure*}[!t]
\centering
\includegraphics[width=\textwidth]{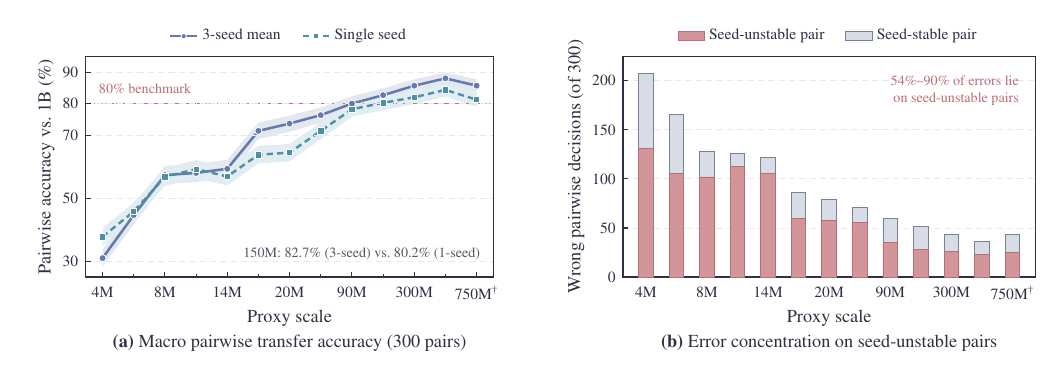}
\caption{All-scale DataDecide pairwise decision replay against 1B consensus targets ($300$ unordered recipe pairs per scale, Table~\ref{tab:t3}). \textbf{Panel a:} macro pairwise transfer accuracy for 3-seed means versus single seeds ($\pm 1$ binomial SE ribbons; 750M$^{\dagger}$ terminates at $41\%$ budget). \textbf{Panel b:} decomposition of wrong pairwise decisions into seed-unstable pairs (where at least one side flips across seeds, accounting for $54\%$--$90\%$ of errors) versus seed-stable pairs.}
\label{fig:t3-replay}
\end{figure*}

\begin{table*}[!t]
\centering
\small
\begingroup
\supptabsetup
\begin{tabularx}{\textwidth}{l C{0.92} C{0.92} C{0.70} C{1.30} C{0.92} C{0.92} C{1.32}}
\toprule
& \multicolumn{4}{c}{\tstrut\bstrut\textbf{Macro Average ($300$ Recipe Pairs)}} & \multicolumn{3}{c}{\textbf{Task Level ($10$ OLMES Benchmarks)}} \\
\cmidrule(lr){2-5} \cmidrule(l){6-8}
\tstrut\bstrut\textbf{Proxy Scale} & \textbf{3-Seed (\%)} & \textbf{1-Seed (\%)} & \textbf{Errors} & \textbf{Unstable Share} & \textbf{3-Seed (\%)} & \textbf{1-Seed (\%)} & \textbf{Unstable Share} \\
\midrule
\tstrut 4M   & 31.0 & 37.8 & 207 & 63\% & 54.9 & 54.2 & 80\% \\
6M   & 44.7 & 45.8 & 166 & 64\% & 59.2 & 56.2 & 78\% \\
8M   & 57.3 & 56.8 & 128 & 80\% & 64.7 & 60.9 & 80\% \\
10M  & 58.0 & 59.2 & 126 & 90\% & 64.0 & 60.3 & 82\% \\
14M  & 59.3 & 56.9 & 122 & 87\% & 66.9 & 62.1 & 82\% \\
16M  & 71.3 & 63.8 & 86  & 70\% & 66.1 & 63.4 & 79\% \\
20M  & 73.7 & 64.4 & 79  & 73\% & 64.4 & 62.4 & 77\% \\
\rowcolor{bluerow}\textbf{60M}  & \textbf{76.3} & 71.3 & 71  & 79\% & 69.0 & 66.9 & 78\% \\
90M  & 80.0 & 78.2 & 60  & 58\% & 73.9 & 70.5 & 80\% \\
\rowcolor{bluerow}\textbf{150M} & \textbf{82.7} & 80.2 & 52  & 54\% & 75.3 & 72.1 & 76\% \\
300M & 85.7 & 82.0 & 43  & 60\% & 82.3 & 78.6 & 86\% \\
530M & \textcolor{cnavy}{\textbf{88.0}} & \textcolor{cnavy}{\textbf{84.3}} & 36  & 64\% & \textcolor{cnavy}{\textbf{85.7}} & \textcolor{cnavy}{\textbf{81.7}} & 86\% \\
\bstrut 750M$^{\dagger}$ & 85.7 & 81.2 & 43 & 58\% & 82.8 & 78.6 & 87\% \\
\bottomrule
\end{tabularx}
\endgroup
\caption{Pairwise recipe-ranking transfer accuracy against 1B across all DataDecide proxy scales, supplementing Section~\ref{sec:ranking-divergence} and Table~\ref{tab:estimands}. Unstable Share denotes the fraction of pairwise errors occurring on seed-unstable pairs; $^{\dagger}$750M ends at $41\%$ of nominal token budget.}
\label{tab:t3}
\end{table*}

Across DataDecide's $25$ mixtures ($\binom{25}{2} = 300$ unordered recipe pairs), Figure~\ref{fig:t3-replay} and Tables~\ref{tab:t3}--\ref{tab:regret} report 3-seed-mean and single-seed pairwise transfer accuracy against 3-seed 1B targets alongside realized 1B top-1 and top-3 selection loss (forfeited 1B macro percentage points relative to the best 1B recipe). At the 150M scale highlighted in DataDecide, our replay yields $80.2\%$ single-seed and $82.7\%$ 3-seed-mean macro pairwise accuracy, yet the realized top proxy recipe (\texttt{DCLM-Baseline (QC FW 3\%)}) ranks $21$st of $25$ at 1B with a $4.7$~pp top-1 loss, nearly matching 4M's $5.9$~pp loss ($24$th of $25$) and well above 60M/90M ($1.9$~pp, $11$th of $25$) and 300M/530M ($0.6$~pp, $6$th of $25$).

\begin{table}[!t]
\centering
\small
\begingroup
\supptabsetup
\setlength{\tabcolsep}{2.8pt}
\begin{tabularx}{\columnwidth}{l C{1.46} C{0.80} C{0.74}}
\toprule
\tstrut\bstrut\textbf{Scale} & \textbf{Top-1 Loss [95\% CI]} & \textbf{Top-3 Loss} & \textbf{1B Rank} \\
\midrule
\tstrut 4M   & \textcolor{crose}{\textbf{5.9}} [1.6, 7.2] & 5.1 & \textcolor{crose}{\textbf{24 / 25}} \\
10M  & 1.1 [0.0, 7.4] & 0.4 & 7 / 25 \\
20M  & 1.1 [0.0, 3.9] & 1.0 & 7 / 25 \\
\rowcolor{bluerow}\textbf{60M}  & 1.9 [0.2, 2.4] & 0.8 & 11 / 25 \\
90M  & 1.9 [1.6, 2.4] & 2.4 & 11 / 25 \\
\rowcolor{bluerow}\textbf{150M} & \textcolor{crose}{\textbf{4.7}} [1.9, 5.3] & 2.2 & \textcolor{crose}{\textbf{21 / 25}} \\
300M & \textcolor{cnavy}{\textbf{0.6}} [0.1, 2.1] & 0.9 & \textcolor{cnavy}{\textbf{6 / 25}} \\
530M & \textcolor{cnavy}{\textbf{0.6}} [0.3, 2.3] & 0.9 & \textcolor{cnavy}{\textbf{6 / 25}} \\
\bstrut 750M$^{\dagger}$ & 1.9 [0.3, 2.4] & 0.9 & 11 / 25 \\
\bottomrule
\end{tabularx}
\endgroup
\caption{Realized 1B top-1 and top-3 selection loss (in 1B macro accuracy percentage points) and 1B target rank across DataDecide proxy scales.}
\label{tab:regret}
\end{table}

\subsection{Hierarchical Measurement-Error (HME) Decomposition}
\label{app:t3-hme}

\begin{table*}[t]
\centering
\small
\begingroup
\supptabsetup
\setlength{\tabcolsep}{2.4pt}
\begin{tabularx}{\textwidth}{l C{0.68} C{1.02} C{1.10} C{1.06} C{1.12} C{0.72} C{1.30}}
\toprule
& \multicolumn{4}{c}{\tstrut\bstrut\textbf{Pairwise Error \& Finite-Seed Attribution}} & \multicolumn{3}{c}{\textbf{Top-1 Pick Risk \& Target Loss (pp)}} \\
\cmidrule(lr){2-5} \cmidrule(l){6-8}
\tstrut\bstrut\textbf{Proxy} & \textbf{Obs.\ Err.} & \textbf{Model Err.\ [CI]} & \textbf{Noise Share} & \textbf{Mean Flip} & \textbf{Excess Risk} & \textbf{Realized} & \textbf{Redraw [95\% CI]} \\
\midrule
\tstrut 90M  & 60 & 58 [31, 97]  & 18.0\% [11, 65]   & 9.2\% [7.1, 14.4] & 11.5\% [2.5, 26.4] & 1.9 & 1.7 [1.7, 1.7] \\
\rowcolor{bluerow}\textbf{150M} & 52 & 52 [25, 101] & \textbf{13.5\%} [8.3, 57]  & 7.2\% [6.3, 12.7] & 10.9\% [1.9, 30.2] & \textcolor{crose}{\textbf{4.7}} & 3.6 [0.2, 4.4] \\
300M & 43 & 42 [20, 76]  & 16.0\% [11, 59]   & 7.2\% [6.3, 12.9] & 6.7\% [0.9, 17.9]  & \textcolor{cnavy}{\textbf{0.7}} & 0.5 [0.2, 1.7] \\
530M & 36 & 33 [21, 62]  & 25.0\% [18, 64]   & 7.8\% [7.2, 12.7] & 3.6\% [1.0, 9.0]   & \textcolor{cnavy}{\textbf{0.6}} & 0.5 [0.0, 1.6] \\
\bstrut 750M$^{\dagger}$ & 43 & 41 [22, 77] & 22.0\% [13, 69] & 8.8\% [7.7, 14.0] & 6.8\% [1.1, 18.7] & 1.8 & 0.8 [0.0, 1.7] \\
\bottomrule
\end{tabularx}
\endgroup
\caption{Hierarchical measurement-error (HME) decomposition on DataDecide macro readouts across resolved proxy scales ($\mathrm{SNR}_{\mathrm{sep}} > 1.3$; pick losses expressed in 1B percentage points on the smoothed 3-checkpoint target).}
\label{tab:hme}
\end{table*}

To separate finite-seed flip error from latent proxy--target discordance while accounting for shared-recipe dependence across the $300$ pairs, we fit an empirical-Bayes bivariate-normal random-effects model $(\mu_r, \nu_r)$ with partially pooled log-variances $u_r = \log \sigma_r^2 \sim \mathcal{N}(2\lambda, (2\zeta)^2)$ calibrated from $s_r^2 \sim \sigma_r^2 \chi^2_2/2$ ($2\hat{\lambda} = \allowbreak \overline{\log s^2} + \gamma$, $(2\hat{\zeta})^2 = \allowbreak \max(\operatorname{Var}(\log s^2) - \pi^2/6, 0.02)$) on a 400-point grid ($20{,}000$ posterior Monte-Carlo draws; Table~\ref{tab:hme}). At 150M, the model predicts $52.4$ expected pairwise errors against $52$ observed, attributing $13.5\%$ ($95\%$ recipe-cluster CI $[8.3\%, 57.0\%]$; $13.8\%$--$14.2\%$ under two-way projection and unsmoothed-target sensitivity checks) of expected pairwise errors to finite-seed noise and the remainder at the point estimate to latent proxy--target shift ($\hat{\rho}_{\mathrm{latent}} = 0.79$, CI $[0.46, 0.99]$).

\subsection{\texorpdfstring{Deconvolved $\mathrm{SNR}_{\mathrm{sep}}$ Diagnostics and Head-to-Head Comparison}{Deconvolved SNRsep Diagnostics and Head-to-Head Comparison}}
\label{app:t3-snr-ci}

\begin{table*}[t]
\centering
\small
\begingroup
\supptabsetup
\setlength{\tabcolsep}{1.7pt}
\begin{tabularx}{\textwidth}{l C{0.86} C{0.86} C{0.78} C{1.04} C{1.96} C{0.84} C{0.86} C{0.90} C{0.90}}
\toprule
& & \multicolumn{4}{c}{\tstrut\bstrut\textbf{Separability \& Bootstrap Uncertainty}} & \multicolumn{4}{c}{\textbf{Robustness Variants \& Welch Overlap}} \\
\cmidrule(lr){3-6} \cmidrule(l){7-10}
\tstrut\bstrut\textbf{Scale} & \textbf{Het.\ Ratio} & \textbf{Obs.\ SNR} & \textbf{$\mathrm{SNR}_{\mathrm{sep}}$} & \textbf{95\% CI} & \textbf{Untrunc.\ Diff.\ ($10^{-5}$)} & \textbf{Trimmed} & \textbf{Med.\ Var.} & \textbf{In Welch} & \textbf{RMS $\hat{\sigma}$} \\
\midrule
\tstrut 4M   & 1.08 & 0.67 & 0.30 & [0.00, 0.68] & $+0.7$ [$-1.5$, $+2.7$] & 0.43 & 0.26 & 93.7\% & 0.00909 \\
6M   & 2.72 & 1.41 & 0.63 & [0.17, 1.03] & $+1.8$ [$+0.2$, $+3.3$] & 0.79 & 0.87 & 83.7\% & 0.00669 \\
8M   & 2.65 & 1.08 & 0.33 & [0.00, 0.70] & $+0.5$ [$-0.8$, $+1.7$] & 0.46 & 0.45 & 95.7\% & 0.00661 \\
10M  & 4.03 & 1.00 & \zval & [0.00, 0.43] & $-0.5$ [$-1.9$, $+0.8$] & \zval & \zval & 93.0\% & 0.00774 \\
14M  & 1.40 & 0.77 & 0.29 & [0.00, 0.65] & $+0.6$ [$-1.3$, $+2.4$] & 0.29 & 0.29 & 95.7\% & 0.00838 \\
16M  & 3.32 & 1.68 & 0.72 & [0.25, 1.12] & $+2.8$ [$+0.4$, $+5.0$] & 0.90 & 1.09 & 83.0\% & 0.00740 \\
20M  & 1.23 & 1.07 & 0.77 & [0.48, 1.06] & $+3.1$ [$+1.3$, $+4.7$] & 0.85 & 0.71 & 86.7\% & 0.00719 \\
\rowcolor{bluerow}\textbf{60M}  & 1.21 & 1.49 & \textbf{1.23} & [0.82, 1.52] & $+10.7$ [$+5.2$, $+15.0$] & 1.44 & 1.12 & 72.7\% & 0.00841 \\
90M  & 1.81 & 3.60 & 2.61 & [1.88, 3.42] & $+27.1$ [$+14.8$, $+37.9$] & 2.94 & 2.92 & 47.0\% & 0.00632 \\
\rowcolor{bluerow}\textbf{150M} & 1.29 & 3.67 & \textcolor{cnavy}{\textbf{3.18}} & [2.29, 4.20] & $+40.1$ [$+24.1$, $+54.4$] & 3.65 & 3.01 & 38.7\% & 0.00630 \\
300M & 1.28 & 4.09 & \textcolor{cnavy}{\textbf{3.57}} & [2.54, 4.48] & $+51.4$ [$+28.4$, $+68.4$] & 3.84 & 3.36 & 36.7\% & 0.00636 \\
530M & 1.27 & 3.42 & 2.98 & [2.16, 3.99] & $+53.1$ [$+31.8$, $+70.9$] & 3.44 & 2.80 & 39.3\% & 0.00774 \\
750M$^{\dagger}$ & 4.14 & 5.26 & 2.52 & [1.79, 3.46] & $+45.2$ [$+27.9$, $+59.3$] & 3.20 & 4.27 & 46.7\% & 0.00843 \\
\bstrut 1B   & 2.64 & 5.79 & 3.52 & [2.40, 5.07] & $+41.2$ [$+22.5$, $+59.4$] & 4.47 & 4.75 & 33.0\% & 0.00577 \\
\bottomrule
\end{tabularx}
\endgroup
\caption{All-scale deconvolved $\mathrm{SNR}_{\mathrm{sep}}$ diagnostics, bootstrap intervals, and unadjusted Welch-band containment across DataDecide macro accuracy readouts, accompanying Sections~\ref{sec:ranking-snr}--\ref{sec:ranking-divergence} and Figure~\ref{fig:estimands}a.}
\label{tab:snr-ci}
\end{table*}

Table~\ref{tab:snr-ci} reports all-14-scale diagnostics for $\mathrm{SNR}_{\mathrm{sep}}$ (Equation~\eqref{eq:snr-sep}): the variance heterogeneity ratio $\overline{\hat{\sigma}_r^2} / \allowbreak \operatorname{median}(\hat{\sigma}_r)^2$, observed versus deconvolved SNR, recipe-cluster bootstrap $95\%$ intervals, untruncated signal differences $S^2 - \overline{\hat{\sigma}_r^2}/3$, outlier-trimmed and median-denominator variants, and the share of the $300$ pairs lying inside their unadjusted $95\%$ Welch bands. Two-way recipe-by-seed ANOVA shows shared seed-label variance accounts for only $0.6\%$--$5.5\%$ of residual variance across scales, leaving Welch bands unaffected. Across a 130-cell head-to-head comparison against checkpoint-proxy SNR definitions from \citeauthor{signalandnoise2025}~\shortcite{signalandnoise2025}, measured-seed $\mathrm{SNR}_{\mathrm{sep}}$ predicts pairwise transfer at Spearman $+0.83$ ($+0.813$ on the 120 full-budget cells excluding 750M) versus $+0.72$ for range-based checkpoint-proxy SNR (paired bootstrap gain $+0.12$, $95\%$ CI $[+0.05, +0.19]$) and $+0.65$ for SD-based proxy SNR.

\subsection{Multiplicity Rules, Variance Pooling, and 4M Rank Inversion}
\label{app:t3-robust}

\begin{figure*}[t]
\centering
\includegraphics[width=\textwidth]{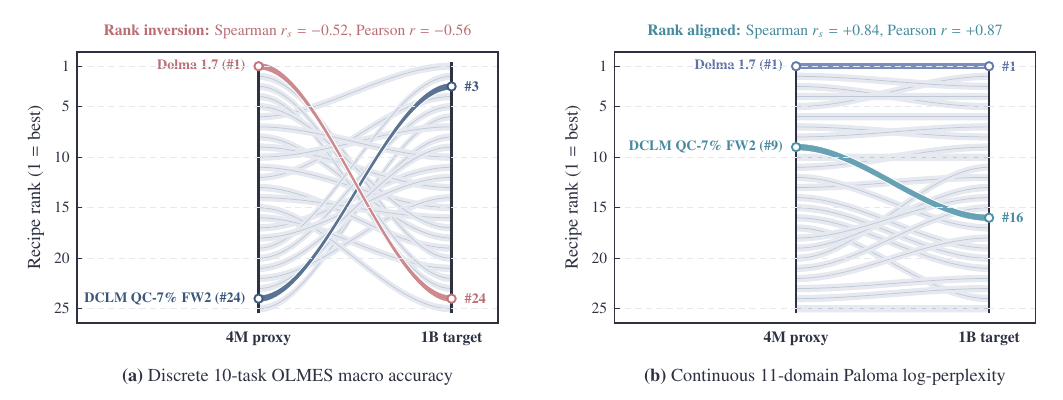}
\caption{Recipe-by-recipe rank trajectories from the 4M proxy to the 1B target across all $25$ DataDecide mixtures ($\text{rank } 1 = \text{best}$). \textbf{Panel a:} on discrete 10-task OLMES macro accuracy, 4M rankings invert against 1B (Spearman $r_s = -0.52$, Pearson $r = -0.56$; \texttt{Dolma1.7} drops from $\#1$ to $\#24$ while \texttt{DCLM QC-7\% FW2} rises from $\#24$ to $\#3$). \textbf{Panel b:} on continuous 11-domain Paloma log-perplexity over the same mixtures, 4M rankings align positively with 1B (Spearman $r_s = +0.84$, Pearson $r = +0.87$).}
\label{fig:t3-inversion}
\end{figure*}

\begin{table}[!t]
\centering
\small
\begingroup
\supptabsetup
\setlength{\tabcolsep}{2.6pt}
\begin{tabularx}{\columnwidth}{l Y Y Y Y Y}
\toprule
& \multicolumn{3}{c}{\tstrut\bstrut\textbf{Pair-Specific Welch}} & \multicolumn{2}{c}{\textbf{Pooled $\sigma$}} \\
\cmidrule(lr){2-4} \cmidrule(l){5-6}
\tstrut\bstrut\textbf{Scale} & \textbf{BH} & \textbf{BY} & \textbf{max-$T$} & \textbf{BH} & \textbf{BY} \\
\midrule
\tstrut 4M   & \zpct & \zpct & \zpct & \zpct & \zpct \\
6M   & 1.3\% & \zpct & \zpct & \zpct & \zpct \\
8M   & \zpct & \zpct & \zpct & \zpct & \zpct \\
10M  & \zpct & \zpct & \zpct & \zpct & \zpct \\
14M  & \zpct & \zpct & \zpct & \zpct & \zpct \\
16M  & \zpct & \zpct & 0.3\% & 4.0\% & \zpct \\
20M  & \zpct & \zpct & \zpct & 7.3\% & \zpct \\
\rowcolor{bluerow}\textbf{60M}  & \textbf{0.0\%} & \textbf{0.0\%} & \textbf{0.0\%} & \textcolor{crose}{\textbf{33.7\%}} & \textcolor{crose}{\textbf{19.3\%}} \\
90M  & 37.0\% & 3.7\% & 4.3\% & 65.3\% & 55.7\% \\
\rowcolor{bluerow}\textbf{150M} & 50.7\% & \textcolor{cnavy}{\textbf{12.0\%}} & 5.0\% & 73.0\% & 64.3\% \\
300M & 55.0\% & 0.7\% & 7.3\% & 73.0\% & 65.7\% \\
530M & 43.3\% & 6.0\% & 5.0\% & 70.7\% & 60.0\% \\
750M$^{\dagger}$ & 39.7\% & 4.3\% & 4.0\% & 61.3\% & 51.7\% \\
\bstrut 1B   & 62.3\% & 16.0\% & 7.7\% & 75.7\% & 66.7\% \\
\bottomrule
\end{tabularx}
\endgroup
\caption{Significant-pair shares out of $300$ macro pairs across all $14$ DataDecide scales under pair-specific Welch vs.\ cross-recipe pooled variances, underlying Figure~\ref{fig:estimands}a and Table~\ref{tab:estimands}.}
\label{tab:decidable}
\end{table}

\begin{table*}[!t]
\centering
\small
\begingroup
\supptabsetup
\setlength{\tabcolsep}{2.8pt}
\begin{tabularx}{\textwidth}{l D{1.04} D{0.98} D{0.98} D{0.98} D{0.98} D{0.98} D{0.98} D{0.98} D{0.98} D{1.06} D{1.06}}
\toprule
& \multicolumn{9}{c}{\tstrut\bstrut\textbf{Byte-Normalized \& Discrete Comparison Scales}} & \multicolumn{2}{c}{\textbf{Extended}} \\
\cmidrule(lr){2-10} \cmidrule(l){11-12}
\tstrut\bstrut\textbf{Readout Metric} & \textbf{4M} & \textbf{6M} & \textbf{8M} & \textbf{10M} & \textbf{14M} & \textbf{16M} & \textbf{20M} & \textbf{60M} & \textbf{90M} & \textbf{150M} & \textbf{300M} \\
\midrule
\tstrut Primary discrete (task default) & 0.79 & 1.18 & 1.09 & 1.00 & 0.94 & 1.24 & 1.10 & 1.49 & 2.07 & 2.89 & 2.70 \\
Raw zero-one accuracy           & 0.82 & 1.23 & 1.07 & 1.18 & 1.13 & 1.09 & 1.22 & 1.53 & 2.38 & 2.96 & 3.68 \\
Length-norm.\ accuracy / char   & 1.00$^{\ddagger}$ & 0.95 & 1.07 & 1.07 & 1.01 & 1.09 & 1.34 & 1.99 & 2.83 & 2.89 & 3.41 \\
Unconditional accuracy          & 0.79 & 1.02 & 0.85 & 1.05 & 1.00 & 1.14 & 1.19 & 1.48 & 2.07 & 2.22 & 2.70 \\
\rowcolor{bluerow}\textbf{\textcolor{cnavy}{Continuous bits-per-byte}} & \textcolor{cnavy}{\textbf{2.36}} & \textcolor{cnavy}{\textbf{2.52}} & \textcolor{cnavy}{\textbf{2.83}} & \textcolor{cnavy}{\textbf{2.83}} & \textcolor{cnavy}{\textbf{2.47}} & \textcolor{cnavy}{\textbf{2.75}} & \textcolor{cnavy}{\textbf{1.99}} & \textcolor{cnavy}{\textbf{4.49}} & \textcolor{cnavy}{\textbf{8.26}} & \dval & \dval \\
Correct probability / char      & 2.68 & 3.09 & 2.89 & 2.94 & 2.70 & 3.04 & 1.90 & 3.81 & 7.74 & 8.86 & 11.58 \\
Correct logit / char            & 2.36 & 2.53 & 2.83 & 2.83 & 2.47 & 2.75 & 1.99 & 4.49 & 8.26 & 11.25 & 15.52 \\
Normalized probability / char   & 1.19 & 1.48 & 1.46 & 1.31 & 1.72 & 1.53 & 1.38 & 2.12 & 2.87 & 3.86 & 3.95 \\
\bstrut Logit margin / char     & 2.05 & 1.55 & 1.24 & 1.24 & 1.08 & 1.18 & 1.48 & 1.86 & 2.45 & 3.62 & 4.11 \\
\midrule
\rowcolor{ourslight}\tstrut Ratio bpb / primary (observed)    & $2.99\times$ & $2.14\times$ & $2.60\times$ & $2.83\times$ & $2.63\times$ & $2.22\times$ & $1.81\times$ & $3.01\times$ & $3.99\times$ & \dval & \dval \\
\rowcolor{ourslight}\bstrut Ratio bpb / primary (deconvolved) & $5.00\times$ & $2.93\times$ & $2.91\times$ & $5.83\times$ & $3.34\times$ & $3.00\times$ & $2.19\times$ & $1.91\times$ & $2.17\times$ & \dval & \dval \\
\bottomrule
\end{tabularx}
\endgroup
\caption[Task-median observed SNR across nine evaluation readouts]{Task-median observed SNR across nine evaluation readouts on identical DataDecide checkpoints ($25$ mixtures $\times$ $3$ seeds), underlying Figure~\ref{fig:estimands}b. $^{\ddagger}$At 4M, \texttt{boolq} has exact-zero seed SD on accuracy/char (excluding \texttt{boolq} gives $0.92$).}
\label{tab:metric-panel}
\end{table*}

\begin{table*}[t]
\centering
\small
\begin{minipage}[t]{0.470\textwidth}
\centering
\begingroup
\supptabsetup
\setlength{\tabcolsep}{2.8pt}
\begin{tabularx}{\linewidth}{l R R R R R R R}
\toprule
\tstrut\bstrut\textbf{Repetition Epochs} & \textbf{1} & \textbf{2} & \textbf{3} & \textbf{4} & \textbf{5} & \textbf{7} & \textbf{14} \\
\midrule
\tstrut 2.8B unique tokens (B) & 55  & 28 & 18 & 14 & 11 & 9  & 4  \\[2pt]
4.2B unique tokens (B) & 84  & 42 & 28 & 21 & 17 & 12 & 6  \\[2pt]
\rowcolor{ourslight}\tstrut\bstrut\textbf{8.7B target tokens (B)} & \textbf{178} & \textbf{88} & \textbf{58} & \textbf{44} & \textbf{35} & \textbf{25} & \textbf{13} \\
\bottomrule
\end{tabularx}
\endgroup
\caption{Matched unique-token budgets (in billions of tokens) across the seven token-repetition epoch recipes on C4 and OSCAR in Datablations ($5$ seeds per recipe at 2.8B/55B and 4.2B/84B; $1$ target run per recipe at 8.7B/178B).}
\label{tab:e7-tokens}
\end{minipage}\hfill
\begin{minipage}[t]{0.498\textwidth}
\centering
\begingroup
\supptabsetup
\setlength{\tabcolsep}{2.6pt}
\begin{tabularx}{\linewidth}{l l C{0.92} C{0.96} C{1.08} C{1.04}}
\toprule
\tstrut\bstrut\textbf{Proxy} & \textbf{Corpus} & \textbf{$\mathrm{SNR}_{\mathrm{sep}}$} & \textbf{Wins} & \textbf{Transfer} & \textbf{Rank $r_s$} \\
\midrule
\tstrut\icoSq\ \textbf{2.8B} & C4    & 0.77 & 18 / 21 & \textcolor{cnavy}{\textbf{85.7\%}} & $+0.857$ \\
\rowcolor{bluerow}\icoSq\ \textbf{2.8B} & \textbf{OSCAR} & \textbf{1.55} & \textcolor{crose}{\textbf{9 / 21}} & \textcolor{crose}{\textbf{42.9\%}} & $-0.071$ \\
\icoSq\ \textbf{4.2B} & C4    & 0.47 & 19 / 21 & \textcolor{cnavy}{\textbf{90.5\%}} & $+0.893$ \\
\rowcolor{bluerow}\bstrut\icoSq\ \textbf{4.2B} & \textbf{OSCAR} & \textbf{1.49} & \textcolor{crose}{\textbf{9 / 21}} & \textcolor{crose}{\textbf{42.9\%}} & $-0.071$ \\
\bottomrule
\end{tabularx}
\endgroup
\caption[Corpus-split 14-task macro sub-panels on Datablations]{Corpus-split 14-task macro sub-panels on Datablations ($7$ epoch settings\sarr$21$ pairs per row against single-run 8.7B targets), underlying Section~\ref{sec:ranking-crossstack}, Table~\ref{tab:estimands}, and Figure~\ref{fig:crossstack}c.}
\label{tab:e7-corpus}
\end{minipage}
\end{table*}

Table~\ref{tab:decidable} compares significant-pair shares across all $14$ DataDecide scales under pair-specific Welch--Satterthwaite variances (with BH, Benjamini--Yekutieli, and parametric max-$T$ control) versus naive cross-recipe variance pooling ($s_p^2 = \overline{\hat{\sigma}_r^2}$, $\nu = 50$). At 60M, pair-specific Welch testing certifies $0.0\%$ ($0/300$) winners under all three multiplicity rules, whereas variance pooling claims $33.7\%$ ($101/300$) pairs under BH and $19.3\%$ ($58/300$) under BY ($65.3\%$--$73.0\%$ pooled BH across 90M--300M vs.\ $0.7\%$--$12.0\%$ Welch+BY).

At 4M (Figure~\ref{fig:t3-inversion}), macro discrete-accuracy rankings invert against 1B (Pearson $r = -0.56$, Spearman $r_s = -0.52$; family-cluster bootstrap $95\%$ interval $[-0.72,\allowbreak -0.08]$, Rademacher wild-cluster $[-0.58,\allowbreak -0.34]$, label-permutation $p = 0.002$). Only three DataDecide pools repeat slightly at 1B ($1.02$--$1.22$ epochs) and none at $\le 750$M; excluding those three mixtures leaves the 4M correlation at $-0.53$, ruling out token-repetition mismatch~\cite{zhou2026repetition} as the 4M driver. By contrast, 11-domain continuous Paloma log-perplexity at 4M aligns positively with 1B ($r = +0.87$, $85.3\%$ pairwise transfer), while task-level continuous bpb at 4M still inverts ($r = -0.33$, $38.7\%$ pairwise transfer) despite observed task-median SNR rising to $2.36$, underscoring that local SNR does not guarantee target alignment.

\subsection{Continuous vs.\ Discrete Readout SNR Panel}
\label{app:metric-panel}

Table~\ref{tab:metric-panel} reports task-median observed SNRs when re-scoring identical DataDecide checkpoints ($25$ mixtures $\times$ $3$ bundled seeds) across nine discrete and continuous scoring readouts released by \citeauthor{signalandnoise2025}~\shortcite{signalandnoise2025}, underlying Figure~\ref{fig:estimands}b. Across 4M--90M (the scales where byte-normalized bits-per-byte is recorded), continuous bpb lifts task-median observed SNR by $1.81\times$ to $3.99\times$ ($1.91\times$ to $5.83\times$ after finite-seed deconvolution), and unnormalized correct logit per character extends the same pattern through 150M ($11.25$) and 300M ($15.52$).

\subsection{Cross-Stack Datablations 28-Cell and DataDecide 120-Cell Verification}
\label{app:t3-e7}

To validate target-free $\mathrm{SNR}_{\mathrm{sep}}$ on an independent architecture, tokenizer, and recipe axis (Section~\ref{sec:ranking-crossstack}, Table~\ref{tab:estimands}, and Figure~\ref{fig:crossstack}), we parse all $1{,}530$ released \texttt{rankeval} CSVs from Datablations~\cite{muennighoff2023scaling} across $255$ run repositories. Each repository provides complete $0$- through $5$-shot evaluations (\texttt{metric=acc}) across $14$ benchmarks (\texttt{anli\_\allowbreak r1}, \texttt{anli\_\allowbreak r2}, \texttt{anli\_\allowbreak r3}, \texttt{arc\_\allowbreak challenge}, \texttt{arc\_\allowbreak easy}, \texttt{boolq}, \texttt{cb}, \texttt{copa}, \texttt{hellaswag}, \texttt{piqa}, \texttt{rte}, \texttt{sciq}, \texttt{story\allowbreak cloze\_\allowbreak 2016}, and \texttt{wino\allowbreak grande}), averaged equally across all six shot settings per run and task.

Proxies comprise $2.8$B ($55$B total tokens) and $4.2$B ($84$B total tokens) GPT-2 models across $14$ recipes ($7$ C4 and $7$ OSCAR epoch settings, Table~\ref{tab:e7-tokens}), each trained with $n_r = 5$ seeds ($140$ matched proxy runs), paired by corpus and repetition epoch against the $14$ matching single-run $8.7$B ($178$B total tokens) targets (excluding three unmatched auxiliary 8.7B runs: C4 \texttt{25bopt} and two \texttt{4b} unique-token runs). Within each of the $14 \text{ tasks} \times 2 \text{ proxy scales} = 28$ cells ($91$ non-tied target pairs in $24$ cells and $90$ in $4$ cells), Equation~\eqref{eq:snr-sep} gives target-free $\mathrm{SNR}_{\mathrm{sep}}$, tracking observed pairwise transfer against 8.7B at Spearman $r_s = +0.839$ ($+0.8386$ exact; $+0.921$ across the $14$ cells at 2.8B and $+0.783$ across the $14$ cells at 4.2B; Figure~\ref{fig:crossstack}b). On DataDecide's primary $10 \text{ OLMES tasks} \times 12 \text{ full-budget proxy scales} = 120$ cells ($299$--$300$ non-tied pairs per cell against 3-seed, 3-checkpoint-smoothed 1B targets, excluding budget-truncated 750M), the identical formula yields Spearman $r_s = +0.813$ ($+0.8133$ exact; Figure~\ref{fig:crossstack}a). Aggregating the $14$ tasks first within each corpus to form $7$-epoch macro trajectories ($21$ pairs per corpus and proxy scale; Table~\ref{tab:e7-corpus}) isolates the OSCAR scale-shift counterexample: five-seed OSCAR proxies achieve roughly double C4's separability ($1.55$ and $1.49$ vs.\ $0.77$ and $0.47$) as multi-epoch proxy scores fall through $14$ epochs, yet pairwise transfer drops to $9/21$ ($42.9\%$, rank $r_s = -0.071$) because the 8.7B OSCAR target peaks at $5$ epochs ($+1.02$~pp above $1$ epoch).

\section{Release-Level Label--Configuration Mismatch in PolyPythias}
\label{app:case}

\begin{table}[!t]
\centering
\small
\begingroup
\supptabsetup
\begin{tabularx}{\columnwidth}{l R}
\toprule
\tstrut\bstrut\textbf{Directory (\texttt{lambada\_openai})} & \textbf{Excluded Files} \\
\midrule
\tstrut\texttt{pythia-410m-seed1} & 104 \\
\texttt{pythia-410m-seed2} & 108 \\
\texttt{pythia-410m-seed3} & 152 \\
\texttt{pythia-410m-seed4} & 154 \\
\texttt{pythia-410m-seed5} & 154 \\
\texttt{pythia-410m-seed6} & 154 \\
\texttt{pythia-410m-seed7} & 116 \\
\texttt{pythia-410m-seed8} & 116 \\
\bstrut\texttt{pythia-410m-seed9} & 37  \\
\midrule
\rowcolor{oursbg}\tstrut\bstrut\textbf{Total excluded JSON files} & \textcolor{cnavy}{\textbf{1{,}095}} \\
\bottomrule
\end{tabularx}
\endgroup
\caption{Per-directory breakdown of the $1{,}095$ PolyPythias evaluation JSONs (\texttt{lambada\_\allowbreak openai}, commit \texttt{0ed1e408}) excluded by our directory--model consistency filter.}
\label{tab:bug}
\end{table}

In \texttt{lm-eval}, the \texttt{pretrained=} identifier passed to \texttt{--model\allowbreak\_args} is encoded directly into each output path's model subdirectory (\texttt{/} mapped to \texttt{\_\_}). Every evaluation path ingested from PolyPythias~\cite{polypythias2025} (pinned commit \texttt{0ed1e408}) is screened by an automated directory--model consistency filter verifying that this inner \texttt{lm-eval} model subdirectory matches the enclosing seed directory (with \texttt{07\_\allowbreak parse\_\allowbreak polypythias.py} additionally verifying each JSON's internal \texttt{config.\allowbreak model\_\allowbreak args} when rebuilding from raw upstream files). This filter flags and excludes $1{,}095$ released \texttt{lambada\_\allowbreak openai} files under \texttt{pythia-\allowbreak 410m-\allowbreak seed1} through \texttt{seed9} (Table~\ref{tab:bug}): although filed under nine distinct seed directories in the 2024-08-15 evaluation batch, their model subdirectories (\texttt{EleutherAI\_\_\allowbreak pythia-\allowbreak 410m}) and inspected \texttt{config.\allowbreak model\_\allowbreak args} entries point to the base checkpoint (\texttt{EleutherAI/\allowbreak pythia-\allowbreak 410m}), yielding nine bit-identical terminal trajectories with artificial cross-seed standard deviation $0$. Excluding these mislabeled re-evaluations leaves the \texttt{lambada\_\allowbreak openai} slice at 410M unmeasured rather than spuriously noise-free; all released Pythia weights remain unaffected.

\FloatBarrier
\end{document}